%% file: main.tex
\documentclass[letterpaper]{article} 
\usepackage{aaai2027}  
\usepackage{amsmath}
\usepackage{amssymb}

\usepackage[hyphens]{url}  
\usepackage{graphicx} 
\usepackage{subcaption}
\usepackage{natbib}  
\usepackage{caption} 
\usepackage{algorithm}
\usepackage{algorithmic}
\usepackage{booktabs}
\usepackage{newfloat}
\usepackage{listings}
\DeclareCaptionStyle{ruled}{labelfont=normalfont,labelsep=colon,strut=off} 
\floatstyle{ruled}
\newfloat{listing}{tb}{lst}{}
\floatname{listing}{Listing}

\usepackage{booktabs}

\usepackage{xcolor}

\title{Soft Order-Preserving Imitation Learning from Observations}
\author{
    {Chenyu Wang}\equalcontrib,
    {Tingting Long}\equalcontrib,
    {Sheng Yue}\corresponding
}
\affiliations{
    {School of Cyber Science and Technology, Sun Yat-sen University Shenzhen Campus}\\
    {\{wangchy287, longtt\}@mail2.sysu.edu.cn, yuesh5@mail.sysu.edu.cn}
}

\begin{document}

\maketitle

\begin{abstract}
In this paper, we study how to appropriately preserve expert temporal information in Imitation Learning from Observation (IfO). Existing methods either overlook temporal structure or impose brittle constraints based on absolute timestep synchronization or monotonic progress, potentially excluding valid correspondences under variations in execution speed or recurring motion phases. We propose ROPI, a soft order-preserving IfO method built on a regularized optimal transport framework. ROPI augments the original Wasserstein-based formulation with an inverse-difference moment to encourage relative-order-consistent matches and a structured KL regularizer to preserve plausible asynchronous alternatives. Together, they promote relative-order preservation in complementary ways without enforcing rigid alignment. Experiments on 20 continuous-control tasks demonstrate that ROPI consistently outperforms existing methods in final performance while achieving a substantially faster convergence speed. {The project page is available at \url{https://ataraxyyeah.github.io/ROPI/}.} 


\end{abstract}


\section{Introduction}

Imitation Learning from Observation (IfO) learns a policy from expert observation sequences, such as state trajectories or videos, without access to expert actions~\cite{torabi2018behavioral,torabi2018generative,yang2019imitation,zare2024survey}. This setting substantially broadens the applicability of imitation learning, because expert actions are often costly to collect or tied to a specific embodiment, while observations can be easily acquired from human demonstrations or existing video data~\cite{raychaudhuri2021cross, xu2023xskill,punamiya2025egobridge}. Consequently, IfO has emerged as an important paradigm for robotic manipulation and embodied intelligence, where learning from scalable observational data is essential~\cite{bahl2023affordances,jain2024vid2robot,kareer2025egomimic,zhu2026vision,feng2026human}. 

A central challenge in IfO is to convert an action-free demonstration into dense surrogate rewards that distinguish correct task execution from trajectories that merely encounter visually similar observations. The distinction is particularly important in long-horizon tasks, where success depends not only on reaching relevant states but also on executing the underlying behaviors in an appropriate \emph{temporal order}. A broad class of existing IfO methods matches expert and learner occupancy measures, transition distributions, or observation trajectories~\cite{sun2019provably,liustate,zhu2020off,ma2022versatile,kim2022lobsdice,yan2024offline,bobrin2024align}. Although effective in many settings, these objectives typically do not explicitly encode sequence order and may thus assign similar scores to trajectories that visit comparable observations in different orders.

\begin{figure*}[t]
    \centering
    \includegraphics[width=\linewidth,page=1]{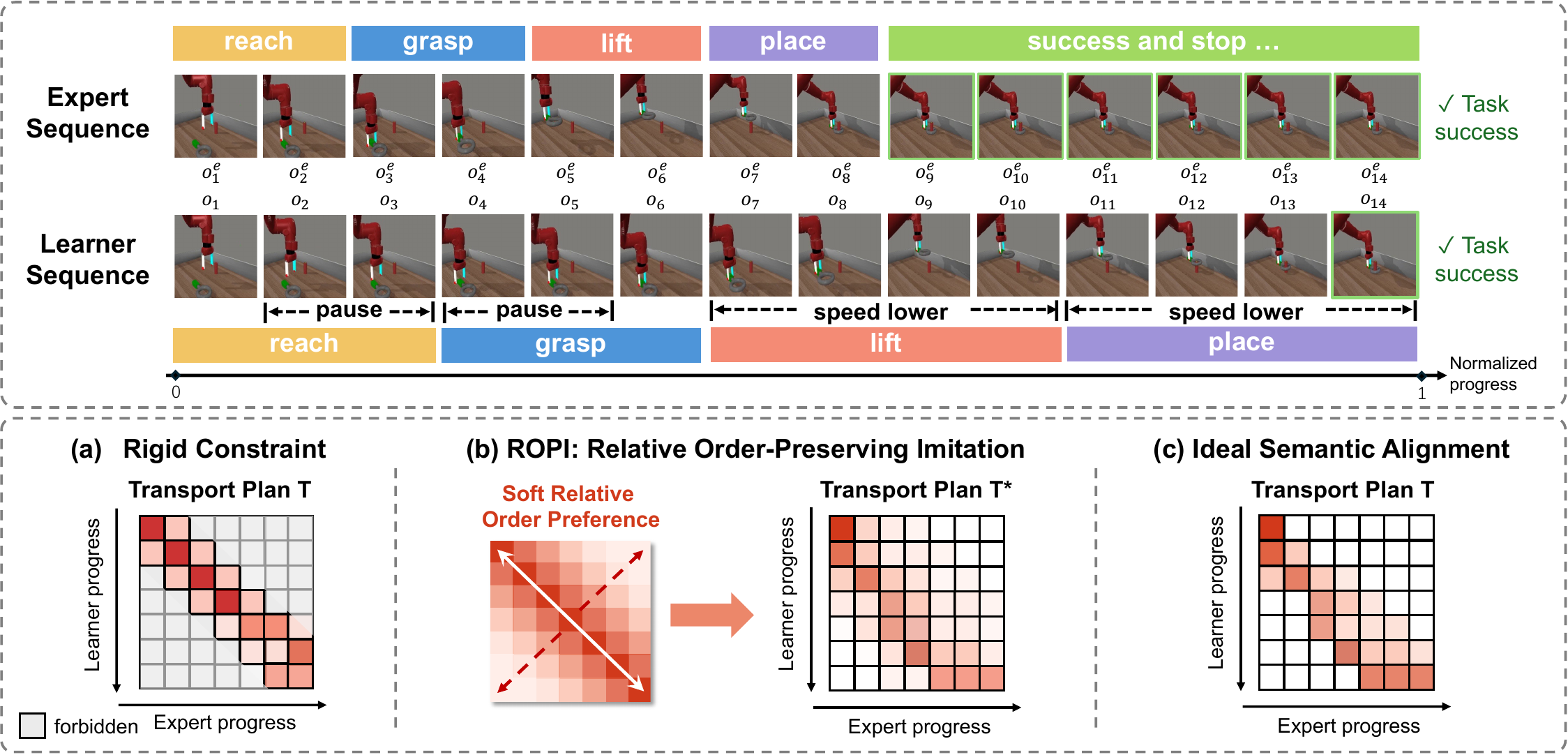}
    \caption{An illustrative example motivating soft order-preserving alignment. (\emph{Top}) The expert and learner successfully complete the same task despite differences in local execution speeds and pause durations. (\emph{Bottom}) In the transport-plan visualizations, \emph{red} indicates assigned transport mass, with darker shades that denote stronger correspondences. (a) Rigid temporal-progress constraints exclude semantically valid correspondences that deviate from a prescribed alignment pattern. (b) ROPI encodes relative order as a soft preference, yielding a dense plan flexible to temporal variation. (c) The corresponding ideal alignment.}
    \label{fig:illustrative_diagram}
\end{figure*}

Recent studies incorporate temporal information in different ways. For example, \citet{fu2024robot} restricts
transport to a fixed-width temporal neighborhood,
\citet{liu2024imitation} organizes learning around a monotonically expanding demonstration prefix, and {\citet{huey2025imitation} enforces predecessor-dependent ordered subgoal coverage}. Yet, these approaches impose relatively rigid assumptions on temporal correspondence or task progress, including task monotonicity, absolute timing, or a single alignment path. Such restrictions may exclude valid correspondences when the learner and expert advance at different local speeds, pause for different durations, or exhibit repeated motion phases (as illustrated in Figures~\ref{fig:illustrative_diagram} and \ref{fig:transport_structures}). They may also attenuate or delay the propagation of informative reward signals, particularly during early training, thereby reducing sample efficiency and slowing convergence. Therefore, it raises a central question: \emph{how can temporal preferences be incorporated without imposing a rigid temporal alignment constraint?}


In this paper, we propose \emph{Relative Order-Preserving Imitation} (ROPI), a \emph{soft} order-preserving IfO method that adapts the Order-Preserving Wasserstein (OPW) for order-aware reward construction without enforcing a hard temporal alignment structure. More specifically, ROPI augments the standard Wasserstein-based IfO formulation with two complementary regularizers: an inverse-difference moment that encourages correspondences at relative-order-consistent stages, and a structured KL regularizer that smooths the transport plan around a full-support temporal prior. Together, they penalize order-inconsistent matches while preserving plausible asynchronous correspondences. The resulting optimal transport plan is then converted into a per-transition reward for policy optimization. Further, we extend ROPI to periodic behaviors via a multi-band temporal prior capturing phase-equivalent correspondences across cycles.

Empirically, ROPI delivers strong gains in both final performance and sample efficiency across $20$ continuous-control tasks. On $16$ Meta-World tasks, it achieves an average success rate of $87.2\%$, outperforming the strongest baseline by $16.9$ percentage points, and the highest AUC on $15$ tasks. On four periodic MuJoCo tasks, ROPI achieves a $95.4\%$ average normalized return and the best normalized AUC on all tasks. The consistently higher AUC demonstrates the superior sample efficiency of ROPI. It also remains robust under moderate execution-speed variation and consistently outperforms the baselines with both pixel- and feature-based observations.

\section{Related Work}
\label{sec:related_work}
\paragraph{Imitation from Observation.}
IfO learns policies from expert state or visual trajectories without expert actions. Representative approaches can be divided into three classes. Action-inference methods such as BCO~\cite{torabi2018behavioral}, ILPO~\cite{edwards2019imitating} and RIDM~\cite{pavse2020ridm} recover latent expert actions via learned dynamics. Inference errors propagate during policy optimization, particularly under dynamics or embodiment mismatch. Distribution-matching methods align expert and learner transitions through adversarial learning~\cite{torabi2018generative,yang2019imitation,zhu2020off,huang2024diffusion} or offline occupancy matching~\cite{kim2022lobsdice,ma2022versatile,li2023mahalo,sikchi2025dual,diwan2025noise, pham2026iostom}, yet they struggle with unstable adversarial rewards or incomplete offline state coverage. OT-based IfO methods~\cite{haldar2023watch,changimitation} mitigate these limitations by building dense rewards from global many-to-many correspondences. {Related OT-based approaches include OTR~\cite{luo2023optimal} for offline reward relabeling, ZILOT~\cite{rupf2025zilot} for zero-shot imitation with a learned world model, and RHyME~\cite{kedia2025rhyme} for retrieving human video segments under execution mismatch.} Nevertheless, vanilla OT treats trajectories as unordered distributions and ignores temporal order, failing to differentiate trajectories passing identical observations in different sequences. This gap motivates temporally aware IfO algorithms.

\paragraph{Temporal Alignment in IfO.}
Recent approaches encode temporal information in different ways. {GDTW~\cite{cohen2021aligning} aligns time series across incomparable spaces via within-space geometry, while SDTW+~\cite{wang2024timeyourrewards} combines soft dynamic time warping with progress bonuses.} ADS~\cite{liu2024imitation} adaptively increases the discount factor so that the learner masters early demonstration stages before later ones. Yet, this monotone-prefix assumption may delay informative rewards for later stages and become restrictive for recurrent or non-monotonic behaviors. TemporalOT~\cite{fu2024robot} applies a fixed diagonal mask to the transport support, restricting matches to a predefined temporal band and thereby assuming approximately synchronized progress. ORCA~\cite{huey2025imitation} encourages ordered subgoal coverage through a recursive reward, but its multiplicative formulation can substantially attenuate later-stage rewards when earlier subgoals are not yet reliably covered, yielding weak feedback early in training. Other approaches, including GPIL~\cite{lee2021generalizable}, Rank2Reward~\cite{yang2024rank2reward}, PROGRESSOR~\cite{ayalew2025progressor}, and TimeRewarder~\cite{liu2025timerewarder} are primarily designed for goal-conditioned tasks. They learn state-wise progress estimators and derive rewards from progress differences between state pairs.

\section{Preliminaries}

\subsection{Imitation Learning from Observations}

We model the problem as a Markov decision process (MDP) $\mathcal{M}=(\mathcal{S},\mathcal{A},\mathcal{P}, {r},\gamma,\mu)$, with state space $\mathcal{S}$, action space $\mathcal{A}$, transition dynamics $\mathcal{P}$, reward function ${r}$, discount factor $\gamma$, and initial-state distribution $\mu$. At timestep $t$, the agent at state $s_t$ receives an observation {$o_t\in\mathcal{O}$} of the state, selects an action $a_t\sim\pi(o_t)$, and transitions to $s_{t+1}$ according to the dynamics. Interaction under $\pi$ induces a learner observation sequence ${\xi^{\pi}}=(o_1,\ldots,{o_n})$. The learner is given a set of expert observation sequences $\{\xi^{\mathrm{e}}=(o_1^{\mathrm{e}},\ldots,{o_m^{\mathrm{e}}})\}$, but neither the corresponding expert actions nor the task rewards. The learner and expert sequences need not have equal lengths.

The objective is to construct a {surrogate reward $\tilde{r}$} from the observation sequences and learn a policy whose behavior matches the expert~\cite{liu2018imitation,sikchi2025dual,fang2026densereward}. The policy-learning objective is
\begin{equation}
\label{eq:ifo_objective}
\max_{\pi}\mathbb{E}_{\pi}\Bigg[\sum_{t=1}^{\infty}\gamma^{t-1}\tilde{r}_t(\xi^{\pi},\xi^{\mathrm{e}})\Bigg].
\end{equation}
Thus, the central problem in IfO is to design $\tilde{r}_t$ that can provide informative learning signals while faithfully capturing the structural correspondence between the learner and expert observation sequences.

\subsection{Wasserstein-Based IfO}
\label{sec:wd_ifo}

Wasserstein-based IfO estimates surrogate rewards via optimal transport (OT)~\cite{villani2009optimal}.\footnote{For simplicity, we define OT in the context of IfO.} Given a predefined ground metric $d$, define the cost matrix $D\in\mathbb{R}^{n\times m}$, where $D_{ij}=d(o_i,o_j^{\mathrm{e}})$ measures the dissimilarity between the $i$-th learner observation and the $j$-th expert observation. A transport plan $T\in\mathbb{R}_+^{n\times m}$ defines a correspondence between the two sequences, where $T_{ij}$ specifies the amount of probability mass assigned between $o_i$ and $o_j^{\mathrm{e}}$. Under uniform empirical distributions, feasible transport plans satisfy
\begin{equation}
\label{eq:transport_polytope}
\Pi=\biggl\{T\in\mathbb{R}_+^{n\times m} \biggm| T\mathbf{1}_{m}=\frac{1}{n}\mathbf{1}_{n},~
T^{\top}\mathbf{1}_{n}=\frac{1}{m}\mathbf{1}_{m}\biggr\}.
\end{equation}
The Wasserstein distance between $\xi^{\pi}$ and $\xi^{\mathrm{e}}$ is defined as the minimum cost of transporting one empirical distribution
to the other:
\begin{equation}
\label{eq:wasserstein}
W_d(\xi^{\pi},\xi^{\mathrm{e}})=\min_{T\in\Pi}\,\langle D,T \rangle_{\mathrm{F}}.
\end{equation}
In practice, an entropy term is commonly introduced to obtain a smoother transport plan and enable efficient computation using Sinkhorn iterations~\cite{cuturi2013sinkhorn}:
\begin{equation}
\label{eq:wd_ifo_plan}
T^{\mathrm o}=\underset{T\in\Pi}{\arg\min}\,\langle D,T \rangle_{\mathrm{F}} - \varepsilon H(T),
\end{equation}
with $H(T)=-\sum_{i,j}T_{i,j}\log T_{i,j}$ and $\varepsilon>0$. The transport-cost contribution of each learner observation is then used as a surrogate reward:
\begin{equation}
\label{eq:ot_proxy_reward}
\tilde{r}^{\mathrm o}_t=-\sum_{j=1}^{m}D_{tj}T^{\mathrm o}_{tj},
\end{equation}
encouraging the learner trajectories to approach the expert distribution. Intuitively, the surrogate reward is high when the learner observation is close to the expert observations that receive high transport mass, and low when it is far from them. The policy is then optimized using standard reinforcement learning (RL) methods.

Despite yielding a global correspondence, original OT discards sequential structure. The matrix $D$ captures only pairwise observation dissimilarity, and $\Pi$ imposes only marginal-mass constraints. As a result, Wasserstein-based IfO can assign the same score to an agent trajectory that follows the expert observations in the correct order and one visiting them in an invalid subgoal order.


\section{Methodology}

A common strategy for exploiting the temporal information is to bias correspondence or policy optimization according to sequence position or estimated task progress. Existing methods instantiate it in different ways, such as fixed temporal windows, monotonic alignment paths, progress-dependent discounting or ordered subgoal coverage (see Section~\ref{sec:related_work} for details). Each mechanism reduces order-insensitive supervision, but their assumptions remain restrictive such that valid correspondences can be excluded. Thus motivated, this section introduces a new IfO framework that exploits temporal order without requiring step-level synchronization.



\subsection{Soft Relative-Order-Preserving Transport}
\label{sec:ropi_formulation}

Our approach is built on OPW~\cite{su2017order}, a regularized optimal transport (OT) formulation incorporating relative temporal order into sequence matching. 
Consider a learner sequence $\xi^\pi=(o_1,\ldots,o_n)$ and an expert sequence $\xi^{\mathrm e}=(o_1^{\mathrm e},\ldots,o_m^{\mathrm e})$. For any correspondence $(i,j)$, define the displacement between their normalized temporal positions as $\delta_{ij}=i/n-j/m$ and the inverse-difference score as:\footnote{One can use $\delta_{ij}=(i-1)/(n-1)-(j-1)/(m-1)$, mapping endpoints to $0$ and $1$, alleviating the unequal-length start-point bias.}
\begin{equation}
    \label{eq:inverse_difference_moment}
    S_{ij}=(1+\delta_{ij}^{2})^{-1},\quad i\in[n],j\in[m].
\end{equation}
$S_{ij}$ is maximized when two observations occupy the same normalized stage and decreases smoothly with their temporal displacement. Denoting $S=(S_{ij})\in\mathbb{R}^{n\times m}$, we define the \emph{inverse-difference moment} of a transport plan $T$ as
\begin{equation}
    \label{eq:inverse_moment}
    \mathcal{I}(T)=\langle S,T\rangle_{\mathrm F},
\end{equation}
which measures the degree to which a transport plan $T$ preserves relative order.


We characterize the correspondence between $\xi^\pi$ and $\xi^{\mathrm e}$ through the following soft order-aware optimal transport:
\begin{equation}
    \label{eq:ropi_transport_plan}
    T^*=\underset{{T\in\Pi}}{\arg\min}\,\langle D,T\rangle_{\mathrm F}    -\lambda_1 \mathcal{I}(T)+\lambda_2\operatorname{KL}(T\|P).
\end{equation}
Here, $D$ is the observation-cost matrix defined in Section~\ref{sec:wd_ifo}, while $\operatorname{KL}(T\|P)$ regularizes the plan toward a temporal prior $P$, defined in Eq.~\eqref{eq:kl_definition}. $\lambda_1$ and $\lambda_2$ are nonnegative hyperparameters that control the relative importance of the two regularizers. Intuitively, since the objective incorporates temporal information with regularization, $T^*$ serves as a soft, order-aware alignment. It allocates transport mass to learner–expert observation pairs that are both behaviorally similar and compatible in relative progress. We elaborate on the roles of the two regularizers in what follows.


\paragraph{Inverse-Difference Moment.}
The regularizer $\lambda_1 \mathcal{I}(T)$ directly rewards transport mass assigned between observations at similar relative stages. Since $S_{ij}$ decreases smoothly and has a bounded, heavy-tailed profile, it discourages large temporal displacement but does not impose an exactly monotone or non-crossing transport plan. Worth mentioning, this term can resolve the permutation ambiguity of standard OT (as stated in Section~\ref{sec:wd_ifo}). Let $m=n,\lambda_2=0$ and assume that the ground metric is definite. Since $\langle D,T\rangle_{\mathrm F}\geq 0$ and $\mathcal{I}(T)\leq 1$, we have $\langle D,T\rangle_{\mathrm F}-\lambda_1 \mathcal{I}(T)\geq-\lambda_1$ for any length-$n$ learner sequence. It is easy to see that the lower bound is attained only when $\xi^\pi=\xi^{\mathrm e}$, that is, the expert sequence \emph{uniquely} minimizes the combined objective.

\paragraph{Structured KL Regularization.}
The second regularizer is the KL divergence between the transport plan and a Gaussian temporal prior:
\begin{equation}
\label{eq:kl_definition}
\operatorname{KL}(T\|P)=\sum_{i=1}^{n}\sum_{j=1}^{m}T_{ij}\log(T_{ij}/P_{ij}).
\end{equation}
$P_{ij}$ is defined as
\begin{equation}
\label{eq:temporal_prior}
P_{ij}=\frac{1}{Z}\exp\left(-\frac{\ell_{ij}^{2}}{2\sigma^{2}}\right),~\mathrm{with}~\ell_{ij}=\frac{\left|\delta_{ij}\right|}
{\sqrt{n^{-2}+m^{-2}}}.
\end{equation}
Here, $Z$ normalizes $P$, and $\sigma$ controls the prior bandwidth. $\ell_{ij}$ measures temporal displacement in units of the joint sampling resolution of the two sequences. Accordingly, $P$ places its largest mass near pairs at comparable normalized stages, while retaining positive support for every possible match. 

The KL regularizer can smooth the mass allocation while preserving the temporal preference encoded by $P$. Without this term, Eq.~(\ref{eq:ropi_transport_plan}) reduces to a linear program and typically produces a sparse transport, concentrating useful supervision on only a few observation pairs. This is especially problematic early in training, when few learner observations closely resemble the expert sequence.
To further clarify the role of the KL regularizer, we decompose it as
\begin{equation}
\label{eq:kl_decomposition}
\operatorname{KL}(T\|P)=-H(T)-\langle T,\log P\rangle_{\mathrm F}.
\end{equation}
The first entropy component distributes mass across plausible alternatives, while the prior-dependent component prevents indiscriminate diffusion. Therefore, for $\lambda_2>0$, Eq.~\eqref{eq:ropi_transport_plan} admits a unique optimal plan, yielding a dense and well-defined correspondence for downstream reward construction.

\paragraph{Complementarity.}
The two regularizers promote relative-order preservation in complementary ways. The inverse-difference moment encourages transport mass between observations at compatible normalized stages, biasing the objective Eq.~\eqref{eq:ropi_transport_plan} toward order-consistent correspondences. In contrast, the KL controls how this temporal preference is distributed, smoothing the plan around the full-support prior $P$ and preserving plausible asynchronous alternatives. In fact, their interplay is made explicit by the Gibbs kernel $K$:
\begin{equation}
    \label{eq:ropi_kernel}
    K = P\odot\exp\left(\frac{\lambda_1 S-D}{\lambda_2}\right),
\end{equation}
where $\odot$ and the exponential are element-wise operations. Clearly, $P$ specifies the baseline temporal preference, $S$ amplifies order-compatible correspondences, and $D$ suppresses observation-dissimilar matches, together inducing a unique and dense transport plan.


\subsection{Order-Aware Surrogate Reward}
\label{sec:ropi_reward}

Building on the soft relative-order-preserving transport, we define the surrogate reward for each time of the learner sequence $\xi^\pi$. Given an expert sequence $\xi^{\mathrm e}$ and transport plan $T^*$ obtained from Eq.~(\ref{eq:ropi_transport_plan}), the reward at $t$ is
\begin{equation}
    \label{eq:reward_single}
    \tilde r_t=-\sum_{j=1}^{m}D_{tj}T_{tj}^{*}.
\end{equation}
$\tilde r_t$ is the negative observation dissimilarity between the agent observation $o_t$ and the expert sequence, weighted by their soft order-aware correspondences.\footnote{The reward can be scaled by the learner-sequence length $n$ to remove the artificial $1/n$ shrinkage across different rollout lengths. We omit it for simplicity.}

When $N$ expert sequences are available, analogously to \cite{huey2025imitation}, we compute an independent transport plan and reward sequence for each expert sequence and retain the most favorable supervision at each step:
\begin{equation}
\label{eq:reward_multi}
\tilde r_t = \max_{1\leq k\leq N} \tilde r_{k,t},
\end{equation}
where $\tilde r_{k,t}$ denotes the reward at timestep $t$ induced by the $k$-th expert sequence. Because all candidate plans share the row marginal $1/n$, these rewards are on a common scale. The maximum is taken over per-timestep rewards, not over transport plans or complete trajectory discrepancies. Thus, the learner can receive (potentially complementary) supervision from different experts at different timesteps.

\paragraph{Why does the reward contain only matching cost?}
The exclusion of the regularization terms from Eq.~\eqref{eq:reward_single} is deliberate. The two regularizers are designed to estimate a well-structured correspondence, rather than to measure imitation quality directly. Specifically, they shape $T^*$ so that learner observations are compatible with expert observations in relative progress. Once this correspondence is established, temporal information enters $\tilde r_t$ implicitly through the transport plan, while the reward itself remains anchored to observation similarity. Adding regularizations directly to the reward would count the same correspondence bias twice and could reward a diagonal or diffuse transport geometry even when the underlying observations are dissimilar.\footnote{We evaluated a `full-objective' reward incorporating the regularization terms. Its performance was not competitive across tasks.}

\subsection{Learning Algorithm}
\label{sec:ropi_learning}

We now present the policy learning algorithm, named \emph{Relative Order-Preserving Imitation} (ROPI), outlined in Algorithm 1 in the Appendix 7. It alternates between reward construction and policy optimization. 

\paragraph{Transport Plan Computation.}
The problem in Eq.~\eqref{eq:ropi_transport_plan} can be solved efficiently using the Sinkhorn algorithm~\cite{sinkhorn1967concerning,cuturi2013sinkhorn}. Given a learner sequence $\xi^\pi$ and an expert sequence $\xi^{\mathrm e}$, we first compute the Gibbs kernel $K = P\odot\exp((\lambda_1 S-D)/\lambda_2)$. The first-order optimality conditions yield the Sinkhorn scaling form:
\begin{equation}
    \label{eq:sinkhorn_solution}
    T^* = \operatorname{diag}(u) K \operatorname{diag}(v),
\end{equation}
where $u\in\mathbb{R}^{n}$ and
$v\in\mathbb{R}^{m}$ are positive scaling vectors. They are obtained by iteratively updating
\begin{equation}
    \label{eq:ropi_sinkhorn_updates}
    u \leftarrow \frac{1}{n}\mathbf{1}_n\oslash(Kv),
    \quad
    v \leftarrow \frac{1}{m}\mathbf{1}_m\oslash(K^\top u).
\end{equation}
Here, $\oslash$ denotes elementwise division. It alternately normalizes the rows and columns of $\operatorname{diag}(u) K \operatorname{diag}(v)$, enforcing the uniform marginal constraints defining $\Pi$ in Eq.~\eqref{eq:transport_polytope}. Then, the resulting transport plan $T^*$ is used to compute the surrogate reward via Eq.~\eqref{eq:reward_single} or Eq.~\eqref{eq:reward_multi}. 

\paragraph{Policy Optimization.}
The current policy $\pi$ interacts with the environment to generate sequences $\{\xi^\pi\}$, stored in the replay buffer. For each sequence and learning timestep $t$, we assign the surrogate reward $\tilde r_t$ using Eq.~\eqref{eq:reward_single} or Eq.~\eqref{eq:reward_multi}. The relabeled transitions are then used to update the policy through an off-policy RL method. Then, repeating this process progressively improves the policy.

\paragraph{Selection of $\lambda_1$ and $\lambda_2$.}
As explained in Section~\ref{sec:ropi_formulation}, the two regularizers have complementary roles. Accordingly, $\lambda_1$ should be chosen so that temporal compatibility can compete with observation similarity. The KL is intended to regularize and densify the order-aware alignment. Thus, $\lambda_2$ can be kept relatively small, providing sufficient smoothing without dominating the objective. Empirically, performance is more sensitive to $\lambda_2$ than to $\lambda_1$: once $\lambda_2$ is properly scaled, ROPI performs reliably over a broad range of $\lambda_1$. The sensitivity results are provided in Section~\ref{sec:ablation} and Appendix 9.


\subsection{Extension to Periodic Behaviors}
\label{sec:ropi_periodic}

\begin{figure}[t]
    \centering
    \includegraphics[width=\columnwidth]
    {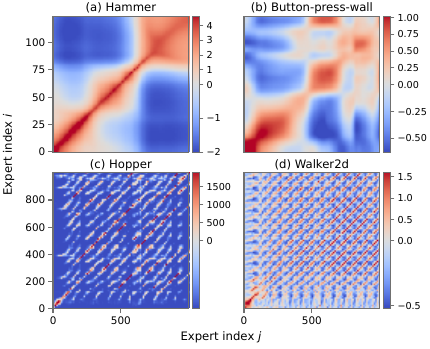}
    \caption{Expert-to-expert transport structures on (a) Hammer, (b) Button-press-wall, (c) Hopper, and (d) Walker2d. Red and blue indicate transport mass above and below uniform allocation, respectively. The transport mass of non-periodic Hammer and Button-press-wall is concentrated predominantly around a diagonal band due to their monotonic task progresses. Periodic Hopper and Walker2d exhibit multiple approximately parallel bands because phase-equivalent transitions recur across different motion cycles.}
    \label{fig:transport_structures}
\end{figure}

\begin{table*}[thb]
    \centering
    \setlength{\tabcolsep}{4pt}
    \begin{tabular}{lccccccc}
        \toprule
        Task & OT & ADS & TemporalOT & ORCA{$^{*}$} & DTW & BCO
        & \textbf{ROPI (Ours)} \\
        \midrule
        Assembly
            & 32.5 (28.7) & 52.5 (17.1) & \underline{75.0 (5.8)}
            & 12.5 (15.0) & 0.0 (0.0) & 0.0 (0.0)
            & \textbf{100.0 (0.0)} \\
        Basketball
            & 22.5 (32.0) & 72.5 (26.3) & \textbf{95.0 (5.8)}
            & 17.5 (35.0) & 2.5 (5.0) & 0.0 (0.0)
            & \underline{92.5 (9.6)} \\
        Bin-picking
            & 30.0 (29.4) & 52.5 (31.0) & \underline{65.0 (5.8)}
            & 7.5 (9.6) & 2.5 (5.0) & 0.0 (0.0)
            & \textbf{75.0 (10.0)} \\
        Box-close
            & 30.0 (31.6) & 55.0 (20.8) & \underline{75.0 (5.8)}
            & 0.0 (0.0) & 7.5 (9.6) & 0.0 (0.0)
            & \textbf{82.5 (9.6)} \\
        Button-press-wall
            & 47.5 (33.0) & 90.0 (8.2) & \underline{92.5 (5.0)}
            & 22.5 (5.0) & 5.0 (5.8) & 0.0 (0.0)
            & \textbf{97.5 (5.0)} \\
        Coffee-push
            & 22.5 (22.2) & \underline{52.5 (32.0)} & 17.5 (5.0)
            & 17.5 (9.6) & 17.5 (9.6) & 0.0 (0.0)
            & \textbf{85.0 (12.9)} \\
        Disassemble
            & 32.5 (33.0) & 55.0 (20.8) & \underline{67.5 (5.0)}
            & 0.0 (0.0) & 5.0 (5.8) & 0.0 (0.0)
            & \textbf{92.5 (5.0)} \\
        Door-open
            & 60.0 (37.4) & 77.5 (9.6) & \underline{80.0 (8.2)}
            & 12.5 (18.9) & 5.0 (5.8) & 0.0 (0.0)
            & \textbf{92.5 (5.0)} \\
        Drawer-open
            & 45.0 (34.2) & \underline{85.0 (23.8)}
            & \underline{85.0 (5.8)} & 40.0 (29.4) & 5.0 (5.8)
            & 0.0 (0.0) & \textbf{95.0 (5.8)} \\
        Faucet-close
            & 37.5 (35.0) & 77.5 (12.6) & 80.0 (0.0)
            & \textbf{92.5 (9.6)} & 5.0 (5.8) & 0.0 (0.0)
            & \underline{85.0 (17.3)} \\
        Hammer
            & 47.5 (25.0) & \textbf{100.0 (0.0)}
            & \underline{80.0 (8.2)} & 32.5 (12.6) & 5.0 (5.8)
            & 0.0 (0.0) & \textbf{100.0 (0.0)} \\
        Hand-insert
            & 42.5 (38.6) & \underline{70.0 (24.5)} & 37.5 (5.0)
            & 10.0 (14.1) & 2.5 (5.0) & 0.0 (0.0)
            & \textbf{92.5 (9.6)} \\
        Plate-slide
            & 57.5 (35.0) & \underline{92.5 (9.6)} & 77.5 (5.0)
            & 27.5 (20.6) & 25.0 (12.9) & 0.0 (0.0)
            & \textbf{100.0 (0.0)} \\
        Shelf-place
            & 20.0 (0.0) & 27.5 (5.0) & \underline{45.0 (5.8)}
            & 25.0 (12.9) & 0.0 (0.0) & 0.0 (0.0)
            & \textbf{65.0 (37.0)} \\
        Stick-push
            & 60.0 (36.5) & 92.5 (5.0) & \underline{97.5 (5.0)}
            & 27.5 (22.2) & 7.5 (5.0) & 0.0 (0.0)
            & \textbf{100.0 (0.0)} \\
        Window-open
            & 0.0 (0.0) & 17.5 (17.1) & \textbf{55.0 (5.8)}
            & \underline{40.0 (29.4)} & 2.5 (5.0) & 0.0 (0.0)
            & \underline{40.0 (14.1)} \\
        \midrule
        Meta-World Average
            & 36.7 & 66.9 & \underline{70.3} & 24.1 & 6.1 & 0.0
            & \textbf{87.2} \\
        \midrule
        Ant
            & \underline{94.3 (4.3)} & \(-0.6\) (1.4) & \(-7.4\) (4.7)
            & \(-5.7\) (0.9) & 0.0 (0.0) & 10.2 (13.9)
            & \textbf{99.4 (2.9)} \\
        HalfCheetah
            & \underline{49.4 (2.7)} & \(-0.9\) (1.8) & \(-1.2\) (2.8)
            & \(-5.7\) (1.1) & 4.4 (8.8) & 11.0 (12.7)
            & \textbf{100.3 (5.5)} \\
        Hopper  
            & \textbf{99.1 (4.3)} & 21.3 (13.1) & 6.3 (6.6)
            & 3.5 (0.4) & 0.0 (0.0) & 16.5 (14.0)
            & \underline{92.1 (1.6)} \\
        Walker2d
            & \underline{75.2 (13.9)} & \(-0.2\) (0.2) & 0.4 (1.0)
            & \(-0.1\) (0.0) & 0.0 (0.0) & 3.3 (2.2)
            & \textbf{89.7 (4.3)} \\
        \midrule
        MuJoCo Average
            & \underline{79.5} & 4.9 & \(-0.5\) & \(-2.0\) & 1.1 & 10.2
            & \textbf{95.4} \\
        \bottomrule
    \end{tabular}
    \caption{{Final performance (\%) with one expert trajectory: mean (standard deviation) over four seeds. Bold and underlined values denote best and second-best. $^{*}$We report ORCA without pretraining, as it performs better overall than the pretrained variant.}}
    \label{tab:main_results}
\end{table*}

\begin{figure*}[t]
    \centering
    \includegraphics[width=\linewidth,page=3]
    {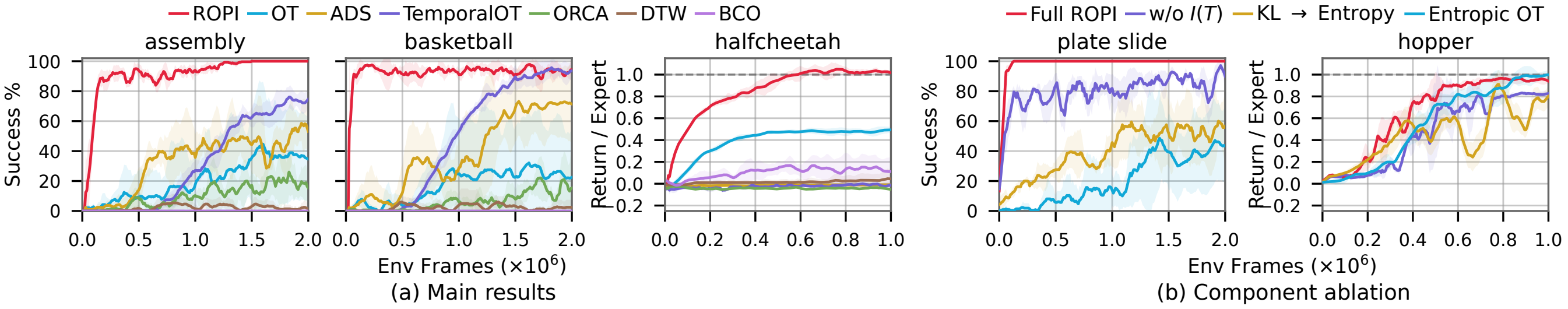}
    \caption{(a) Main-result learning curves; MuJoCo returns are normalized by expert returns. (b) Component ablation curves comparing full ROPI against variants removing $\mathcal{I}(T)$, replacing structured KL regularization with standard entropy, or reducing to entropic OT. Curves and shaded regions report mean and one standard deviation over four seeds (a) and three seeds (b). Full 20-task main results and five-task ablation outcomes are provided in the Appendix 9.}
    \label{fig:main_results_and_ablation}
\end{figure*}

The temporal prior used in Eq.~\eqref{eq:temporal_prior} is suitable for predominantly non-recurrent tasks. Periodic behaviors, such as running and hopping, require a different structure because states at temporally distant positions may correspond to the same motion phase and should therefore remain valid matches, as illustrated in Figure~\ref{fig:transport_structures}. To accommodate such phase equivalence, we extend ROPI to periodic behaviors by modifying the temporal prior.

Specifically, repeated motion phases can be identified by the entropically regularized transport plan $T^{\mathrm o}$ defined by Eq.~\eqref{eq:wd_ifo_plan}, which would produce approximately parallel high-mass bands. Denote the separation between adjacent band centerlines as $L$, measured in steps along an expert sequence, to capture the period. We estimate $L$ via  selecting an expert trajectory, using its initial state $o^{\mathrm e}_1$ as reference and searching the remainder of the trajectory for the temporally nearest recurring state most similar to this reference. The temporal index of the identified state is taken as the duration of the period $L$. Let $\rho=L/m$ be the normalized period and $C=\lceil 1/\rho\rceil+1$ be the bound of the number of cycle offsets. Denote $\mathcal C=\{c\in\mathbb Z:|c|\leq C\}$ as the set of candidate cycle indices.

For $\xi^\pi$ and $\xi^{\mathrm e}$, we define the cycle-aware displacement $\delta_{ij}^{\mathrm{cyc}}$ between agent $o_i$ and expert $o^{\mathrm e}_j$ as the minimum distance to any phase-equivalent band:
\begin{equation}
    \label{eq:periodic_displacement}
    \delta_{ij}^{\mathrm{cyc}} = \min_{c\in\mathcal C}\left| \delta_{ij}-c\rho \right|.
\end{equation}
It is small when the two observations occupy the same phase, even if they belong to different cycles. Then, we substitute the nearest-band displacement into the inverse-difference score:
\begin{equation}
    \label{eq:periodic_score}
    S_{ij}^{\mathrm{cyc}} = (1+(\delta_{ij}^{\mathrm{cyc}})^2)^{-1},
    \quad
    I^{\mathrm{cyc}}(T) = \langle S^{\mathrm{cyc}},T\rangle_{\mathrm F}.
\end{equation}
Analogously, we replace the Gaussian prior centered at $\delta_{ij}=0$ with a mixture centered at every phase-equivalent
$c\rho$:
\begin{equation}
    \label{eq:periodic_prior}
    P_{ij}^{\mathrm{cyc}} = \frac{1}{Z^{\mathrm{cyc}}}\sum_{c\in\mathcal C}\exp\left[-\frac{(\delta_{ij}-c\rho)^2}{2\sigma^2(n^{-2}+m^{-2})}\right].
\end{equation}
$Z_{\mathrm{cyc}}$ is the normalization constant. Finally, substituting $I_{\mathrm{cyc}}$ and $P^{\mathrm{cyc}}$ into Eq.~\eqref{eq:ropi_transport_plan} preserves the same Sinkhorn solver and reward definition. The resulting transport plan aligns transitions with both temporally adjacent and phase-equivalent behavior, allowing ROPI to exploit recurring patterns without sacrificing relative-order consistency within each cycle.

\section{Experiments}
\label{sec:experiments}

We evaluate ROPI on a suite of benchmark tasks. Due to the pace constraints, we present the key results in the main text, while deferring additional results to Appendix 9.


\subsection{Experimental Setup}
\label{sec:experimental_setup}
\paragraph{Tasks.} 
We evaluate ROPI on two benchmarks: 16 robotic manipulation tasks from Meta-World~\cite{yu2020meta} and 4 locomotion tasks from MuJoCo~\cite{todorov2012mujoco}. Meta-World involves structured, mostly non-periodic task progression, whereas MuJoCo tasks feature cyclic state transitions. Together, the 20 tasks enable thorough evaluation of ROPI on temporally structured and periodic behaviors.

\paragraph{Baselines.} 
We compare ROPI with BCO~\cite{torabi2018behavioral}, a model-based method that recovers latent expert actions; OT~\cite{dadashiprimal}, an order-agnostic trajectory-matching method; and temporally aware methods based on sequence alignment or progress modeling, including DTW~\cite{sakoe1978dynamic}, ADS~\cite{liu2024imitation}, TemporalOT~\cite{fu2024robot}, and ORCA~\cite{huey2025imitation}. For all methods, we follow the configurations recommended in their original implementations whenever possible. Additional details are provided in Appendix 8.1.

\paragraph{Implementation Details.}
We utilize DrQ-v2~\cite{yarats2022mastering} for policy optimization on Meta-World and TD3~\cite{fujimoto2018addressing} on MuJoCo. Unless otherwise stated, each method receives a \emph{single} observation-only expert trajectory and has access to neither expert actions nor task rewards. Unless otherwise specified, we use $(\lambda_1,\lambda_2,\sigma)=(50,0.1,1.0)$ on Meta-World and $(0.001,0.001,1.0)$ on MuJoCo. Additional details are provided in Appendix 8.



\begin{figure*}[t]
    \centering
    \includegraphics[width=\linewidth,page=4]
    {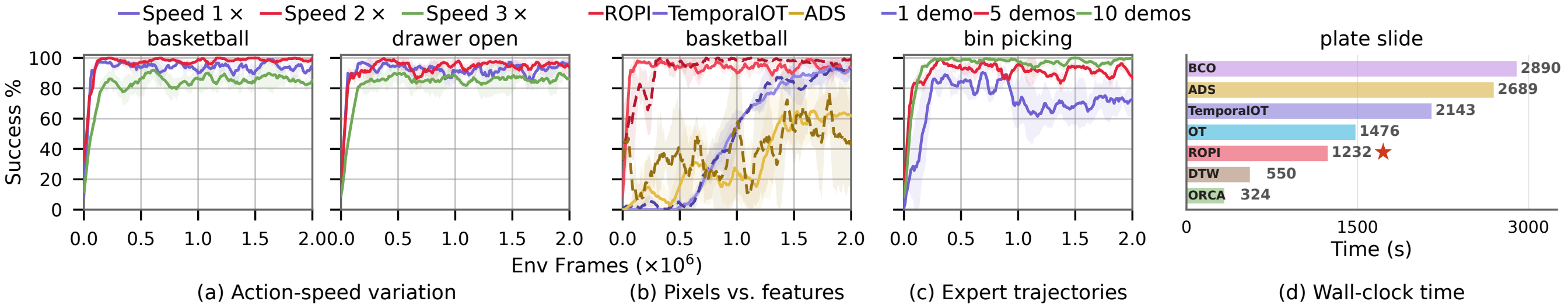}
    \caption{(a) Learning curves of ROPI with $1\times$, $2\times$, and $3\times$ action-speed multipliers. (b) Comparison of pixel- and feature-based transport costs; solid and dashed lines denote pixels and features, respectively. (c) Impact of 1, 5, or 10 expert trajectories. (d) Wall-clock runtime of different methods on Plate-slide after 40K environment frames. Curves and shaded regions in (a)--(c) report mean and one standard deviation across three seeds. Supplementary robustness task results appear in the Appendix 9.}
    \label{fig:robustness_and_runtime}
\end{figure*}

\subsection{Main Results}
\label{sec:main_results}

\paragraph{Final Performance.}
Figure~\ref{fig:main_results_and_ablation}(a) presents learning curves of representative tasks, with complete results provided in Appendix 9, while Table~\ref{tab:main_results} summarizes final performance across all 20 tasks. On Meta-World, ROPI ranks first or joint first on 13 of 16 tasks and achieves an average success rate of $87.2\%$, surpassing TemporalOT ($70.3\%$) and ADS ($66.9\%$). On MuJoCo, ROPI obtains the highest normalized return on three of four tasks and averages $95.4\%$, compared with $79.5\%$ for OT. Notably, it reaches $100.3\%$ of the expert return on HalfCheetah, versus $49.4\%$ for OT. Although OT performs slightly better on Hopper, the overall results demonstrate ROPI's effectiveness on both temporally structured manipulation and periodic locomotion tasks.

\paragraph{Sample Efficiency.}
ROPI achieves the highest AUC on 19 out of 20 evaluated tasks, with full AUC results tabulated in Appendix 9. On Meta-World, it attains an average AUC of $82.2\%$, nearly doubling the $41.9\%$ AUC of strongest baseline ADS. On MuJoCo, ROPI obtains an average AUC of $71.8\%$, exceeding OT’s $52.8\%$ and ranking first on all four tasks. Learning curves show performance gains emerge in early training, rather than only manifesting near the final checkpoint. By assigning each learner transition a reward based on its order-aware alignment with expert trajectories, ROPI can provide dense, informative feedback throughout training.

\paragraph{Computational Efficiency.}
Figure ~\ref{fig:robustness_and_runtime}(d) summarizes wall-clock runtime on Plate-slide over 40K environment frames. ROPI finishes training within 1,232 seconds, outpacing OT, TemporalOT, ADS and BCO by $16.6\%$, $42.5\%$, $54.2\%$ and $57.4\%$, respectively. While ORCA and DTW exhibit lower computation costs, their task performance is markedly inferior across tasks. Thus, ROPI can achieve competitive performance without excessive computational overhead.

\subsection{Ablation and Robustness Analysis}
\label{sec:ablation}

\paragraph{Component Ablation.}
We assess ROPI's two regularizers through three variants: removing the inverse-difference moment $\mathcal{I}(T)$, replacing structured KL regularization with standard entropy, and removing both to recover entropic OT. Figure~\ref{fig:main_results_and_ablation}(b) shows representative tasks, while Appendix 9 Figure 8 reports complete results. Full ROPI achieves the highest normalized AUC on all five tasks and the best final performance on four. Removing $\mathcal{I}(T)$ degrades performance, confirming the value of explicit relative-order guidance. Replacing structured KL with entropy causes a larger drop, demonstrating that the temporal prior provides more than transport smoothing. Entropic OT performs poorly on Meta-World and converges more slowly on Hopper. Overall, the two regularizers provide complementary supervision.

\paragraph{Robustness and Demonstration Quantity.}
Figure~\ref{fig:robustness_and_runtime}(a)--(c) evaluates ROPI under variations in action speed, observation representation, and the number of expert demonstrations. ROPI remains consistently effective across different temporal execution speeds and observation spaces, while additional demonstrations generally improve performance stability. These results indicate that ROPI is robust to practical variations in both observation quality and demonstration availability. Extended results are provided in Appendix 9.

\paragraph{Hyperparameter Sensitivity.}
Appendix 9.4 shows that ROPI is effective over a moderate range of $\lambda_1$ when $\lambda_2$ is properly scaled. Too small a $\lambda_2$ weakens regularization, while too large a value lets the prior overwhelm observation matching. On evaluated tasks, $\sigma=1$ performs most consistently, whereas overly broad priors weaken temporal discrimination. These results support our default hyperparameters.



\section{Conclusion}
We introduce ROPI, a regularized OT-based IfO method that softly preserves expert temporal order. To our knowledge, ROPI is the first to adapt OPW to IfO and substantially outperforms the baselines. Future work will explore task- and training-dependent hyperparameter adaptation, online period estimation for changing behaviors, and real-world video demonstrations.


\section*{Acknowledgments}

This work was supported in part by the National Natural Science Foundation of China under Grant 62572496, the Guangdong Basic and Applied Basic Research Foundation under Grant 2026A1515011265, and the Shenzhen Science and Technology Program under Grant JCYJ20250604175500001.

{\small
\bibliography{refs}
}


\clearpage
\input{appendix}

\end{document}

%% file: appendix.tex
\section{Pseudocode of ROPI Algorithm}
Algorithm~\ref{alg:ropi} presents the complete training procedure of Relative Order-Preserving Imitation (ROPI), including transport-plan optimization, reward relabeling, and policy updates.

\begin{algorithm}[!ht]
\caption{Relative Order-Preserving Imitation (ROPI)}
\label{alg:ropi}
\textbf{Input}: Expert sequence \textcolor{black}{$\xi^{\mathrm e}$}, $\lambda_1$, $\lambda_2$, $\sigma$\\
\textbf{Output}: Learned policy $\pi$
\begin{algorithmic}[1]
\STATE Initialize $\pi$ and replay buffer $\mathcal{B}$
\STATE \textcolor{black}{Determine whether task mode $\mathcal{G}$ is periodic using $\xi^{\mathrm e}$}
\STATE Calibrate $\rho$ and $\mathcal{C}$ using \textcolor{black}{$\xi^{\mathrm e}$} if $\mathcal{G}$ is periodic
\WHILE{the training budget is not exhausted}
    \WHILE{data collection is not complete}
        \STATE Collect a learner sequence $\xi^\pi$ using $\pi$
        \STATE Compute $S,P$ 
        \STATE Set $S\leftarrow S^{\mathrm{cyc}}$, $P\leftarrow P^{\mathrm{cyc}}$ if $\mathcal{G}$ is periodic
        
        \STATE Compute $D$ from $\xi^\pi$ and \textcolor{black}{$\xi^{\mathrm e}$}
        \STATE Set $K\leftarrow P\odot\exp((\lambda_1 S-D)/ \lambda_2)$
        \STATE Set $T^*\leftarrow\operatorname{Sinkhorn}(K)$
        \STATE Set $\tilde r_t\leftarrow-\sum_{j=1}^{m}
        D_{tj}T_{tj}^*$ for each step $t$ and \\
        store relabeled transitions in $\mathcal B$
    \ENDWHILE
    \STATE $\pi\leftarrow\operatorname{RL}(\pi,\mathcal B)$
\ENDWHILE
\STATE \textbf{return} $\pi$
\end{algorithmic}
\end{algorithm}

\section{Experiment Implementation Details}
\label{sec:implementation_details}

\subsection{Baselines}
\label{baselines}
We introduce the baseline methods used in our experiments.

\begin{itemize}
    \item \textbf{Behavioral Cloning from Observation (BCO, (Torabi,
Warnell, and Stone 2018)).}
    BCO addresses the absence of expert action labels through a two-stage learning procedure. It first learns an inverse dynamics model from transitions collected through self-supervised interactions and then uses this model to infer the actions associated with consecutive expert observations. The inferred state--action pairs are subsequently used to train the policy via behavioral cloning.

    \item \textbf{Optimal Transport (OT, (Dadashi et al. 2021)).}
    OT-based imitation treats the agent and expert observation sequences as empirical distributions and computes a transport plan that minimizes their pairwise matching cost. The transport-weighted distances are then converted into dense proxy rewards for downstream reinforcement learning. Since standard OT matches distributions without considering the ordering of their samples, it does not explicitly preserve the temporal structure of the trajectories.

    \item \textbf{Dynamic Time Warping (DTW, (Sakoe and Chiba
1978)).}
    DTW aligns the agent and expert trajectories by finding a minimum-cost monotonic warping path through their pairwise distance matrix. Its monotonicity constraints preserve temporal order while allowing the two trajectories to progress at different speeds or have different lengths. The costs associated with the resulting alignment are used to construct step-wise imitation rewards.

    \item \textbf{Temporal Optimal Transport (TemporalOT, (Fu et al.
2024)). }
    TemporalOT extends standard OT by incorporating contextual and temporal information into trajectory matching. It constructs the transport cost using representations of neighboring observations and applies a diagonal temporal mask to encourage matches between observations at similar stages of the trajectories. The resulting temporally masked transport plan is used to generate dense proxy rewards.

    \item \textbf{Automatic Discount Scheduling (ADS, (Liu et al.
2024)). }
    ADS is designed for tasks with progress-dependent behaviors, in which later stages can only be learned after earlier stages have been mastered. It adaptively schedules the discount factor during reinforcement learning, initially using a small discount factor to emphasize rewards from the early portion of the expert trajectory and gradually increasing it to incorporate rewards from later stages as training progresses.

    \item \textbf{ORdered Coverage Alignment (ORCA, (Huey et al.
2025)). }
    ORCA defines a non-Markovian dense reward based on ordered coverage between the learner trajectory and the expert demonstration. Through dynamic programming, it recursively estimates whether the learner has covered the demonstrated subgoals in the correct order while measuring its current correspondence with the subsequent subgoal. This formulation explicitly encourages both temporal ordering and comprehensive subgoal coverage under temporal misalignment.
\end{itemize}

\subsection{Tasks}
\begin{figure}[H]
    \centering
    \begin{subfigure}[t]{0.235\linewidth}
        \centering
        \includegraphics[width=\linewidth]{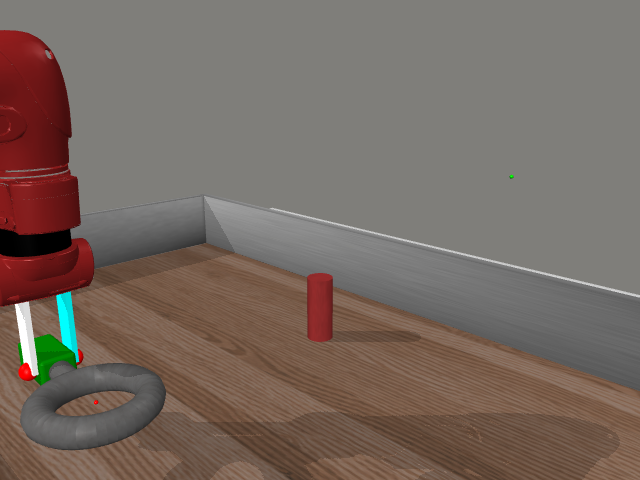}
        \caption{}
        \label{fig:image1}
    \end{subfigure}\hfill
    \begin{subfigure}[t]{0.235\linewidth}
        \centering
        \includegraphics[width=\linewidth]{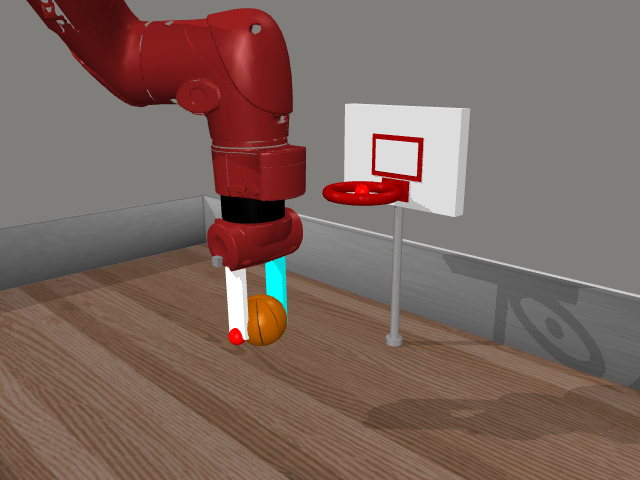}
        \caption{}
        \label{fig:image2}
    \end{subfigure}\hfill
    \begin{subfigure}[t]{0.235\linewidth}
        \centering
        \includegraphics[width=\linewidth]{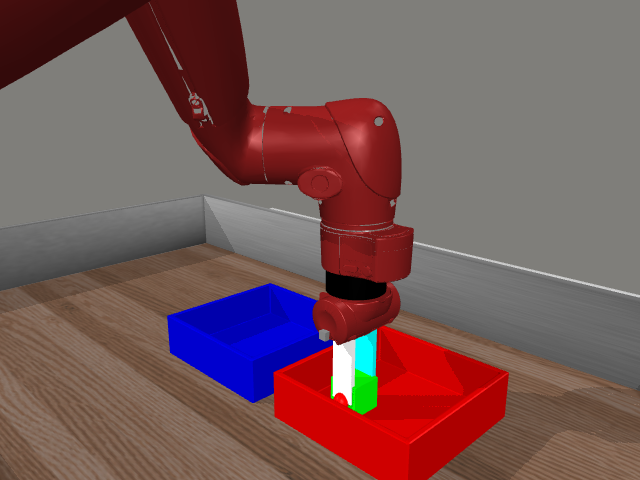}
        \caption{}
        \label{fig:image3}
    \end{subfigure}\hfill
    \begin{subfigure}[t]{0.235\linewidth}
        \centering
        \includegraphics[width=\linewidth]{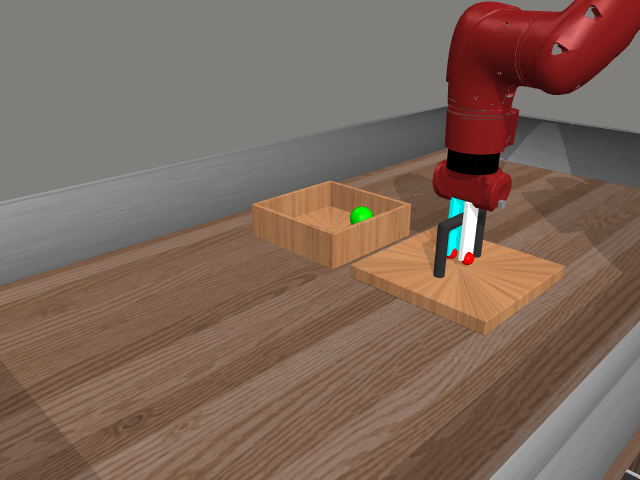}
        \caption{}
        \label{fig:image4}
    \end{subfigure}

    \vspace{0.3em}

    \begin{subfigure}[t]{0.235\linewidth}
        \centering
        \includegraphics[width=\linewidth]{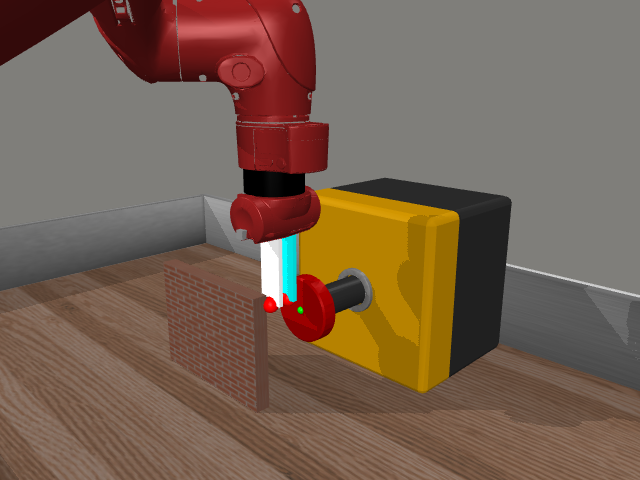}
        \caption{}
        \label{fig:image5}
    \end{subfigure}\hfill
    \begin{subfigure}[t]{0.235\linewidth}
        \centering
        \includegraphics[width=\linewidth]{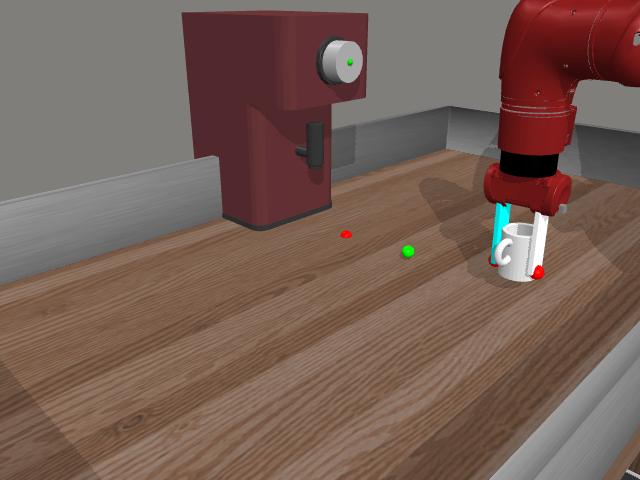}
        \caption{}
        \label{fig:image6}
    \end{subfigure}\hfill
    \begin{subfigure}[t]{0.235\linewidth}
        \centering
        \includegraphics[width=\linewidth]{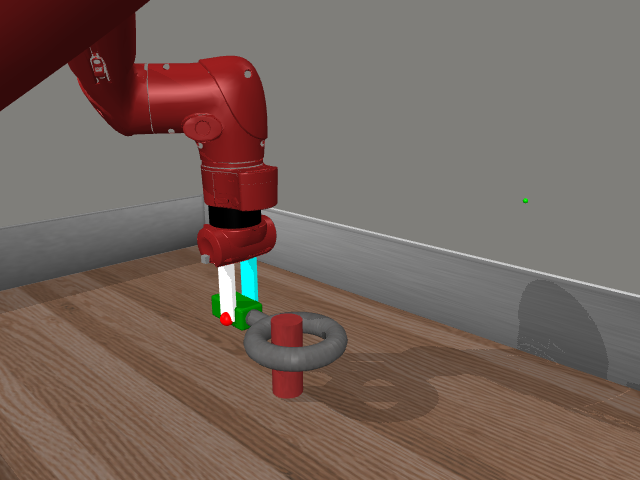}
        \caption{}
        \label{fig:image7}
    \end{subfigure}\hfill
    \begin{subfigure}[t]{0.235\linewidth}
        \centering
        \includegraphics[width=\linewidth]{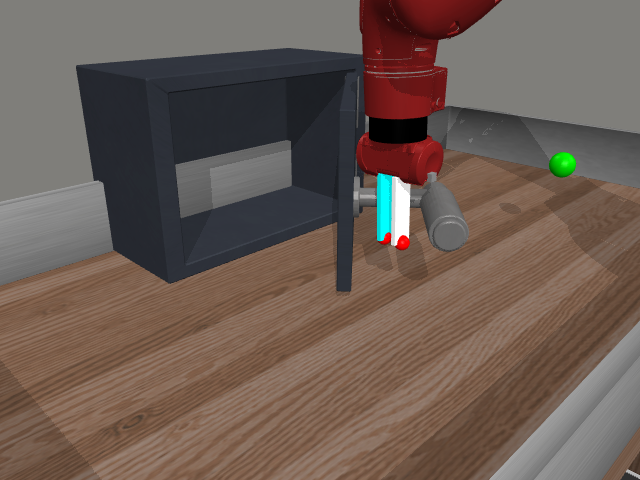}
        \caption{}
        \label{fig:image8}
    \end{subfigure}

    \vspace{0.3em}

    \begin{subfigure}[t]{0.235\linewidth}
        \centering
        \includegraphics[width=\linewidth]{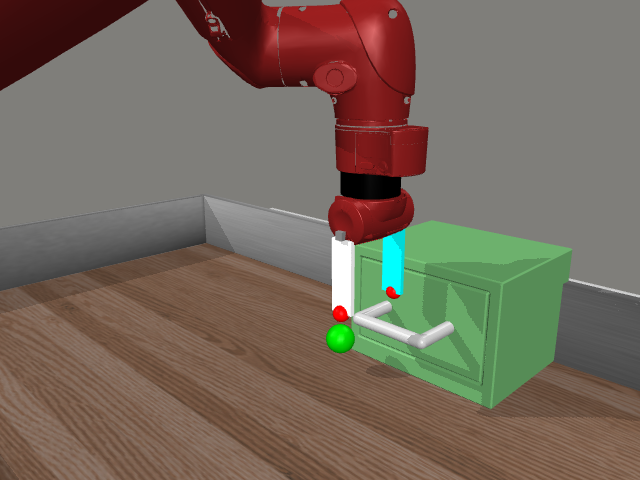}
        \caption{}
        \label{fig:image9}
    \end{subfigure}\hfill
    \begin{subfigure}[t]{0.235\linewidth}
        \centering
        \includegraphics[width=\linewidth]{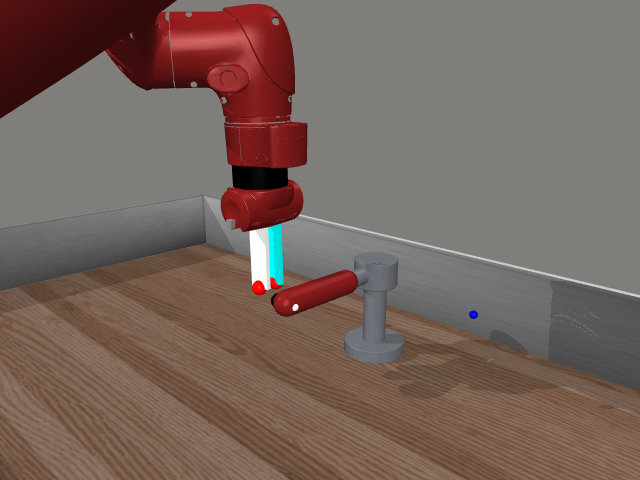}
        \caption{}
        \label{fig:image10}
    \end{subfigure}\hfill
    \begin{subfigure}[t]{0.235\linewidth}
        \centering
        \includegraphics[width=\linewidth]{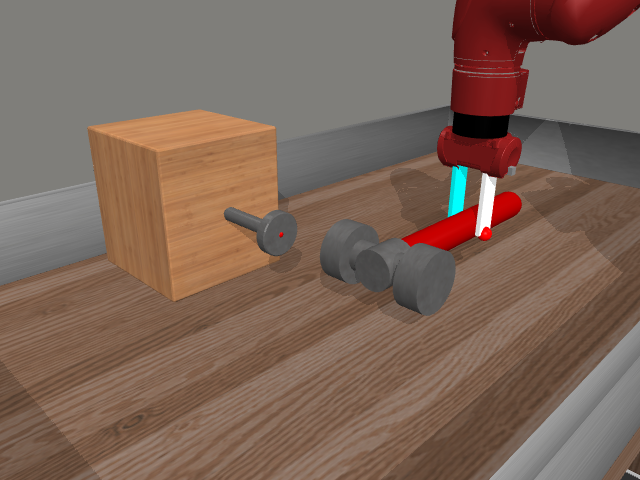}
        \caption{}
        \label{fig:image11}
    \end{subfigure}\hfill
    \begin{subfigure}[t]{0.235\linewidth}
        \centering
        \includegraphics[width=\linewidth]{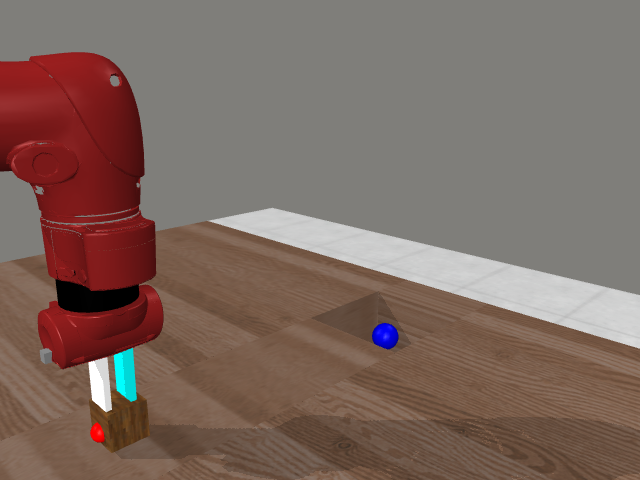}
        \caption{}
        \label{fig:image12}
    \end{subfigure}

    \vspace{0.3em}

    \begin{subfigure}[t]{0.235\linewidth}
        \centering
        \includegraphics[width=\linewidth]{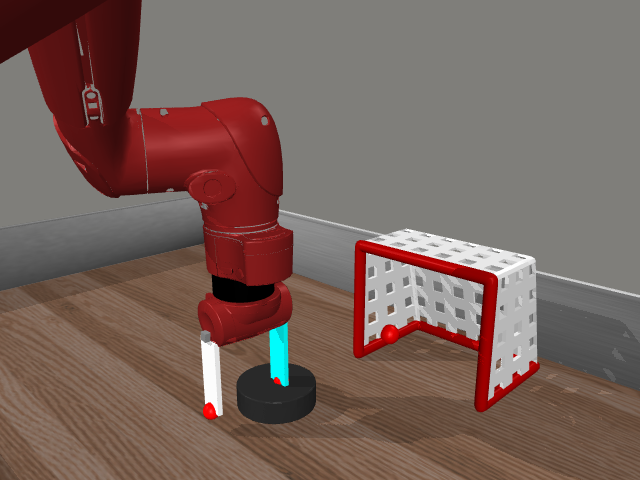}
        \caption{}
        \label{fig:image13}
    \end{subfigure}\hfill
    \begin{subfigure}[t]{0.235\linewidth}
        \centering
        \includegraphics[width=\linewidth]{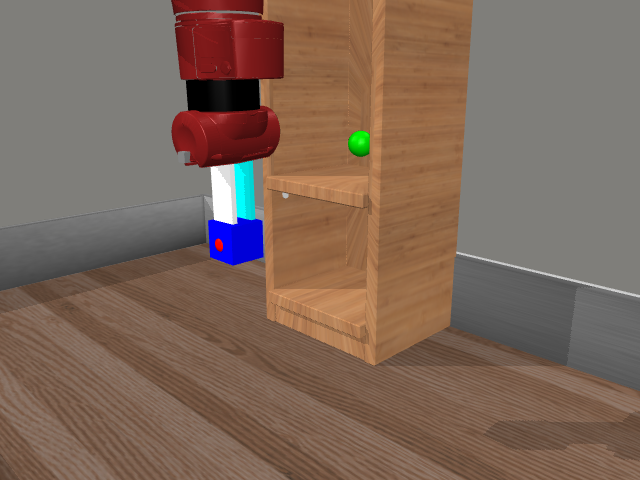}
        \caption{}
        \label{fig:image14}
    \end{subfigure}\hfill
    \begin{subfigure}[t]{0.235\linewidth}
        \centering
        \includegraphics[width=\linewidth]{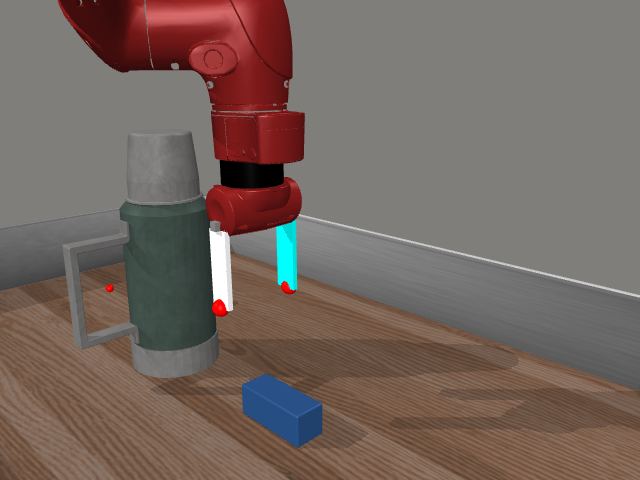}
        \caption{}
        \label{fig:image15}
    \end{subfigure}\hfill
    \begin{subfigure}[t]{0.235\linewidth}
        \centering
        \includegraphics[width=\linewidth]{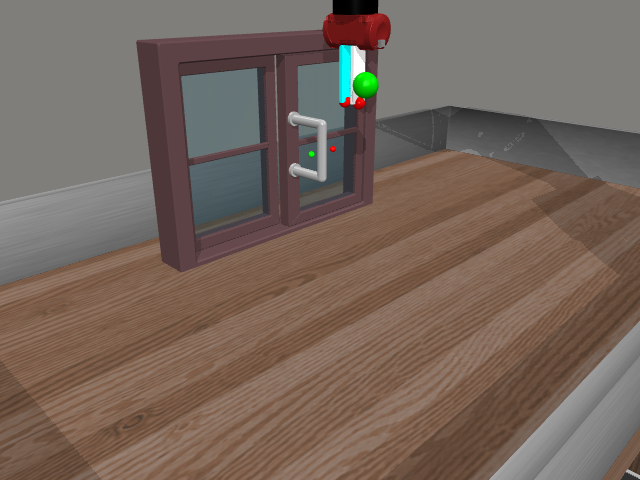}
        \caption{}
        \label{fig:image16}
    \end{subfigure}

    \caption{Visualization of the 16 Meta-World tasks used in our experiments.}
    \label{fig:metaworld}
\end{figure}

\begin{figure}[H]
    \centering

    \begin{subfigure}[t]{0.48\linewidth}
        \centering
        \includegraphics[width=\linewidth]{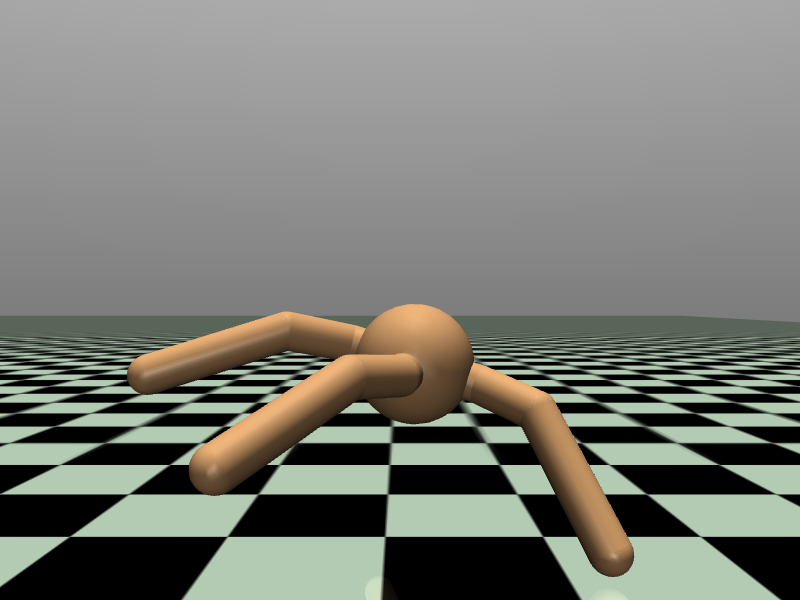}
        \caption{}
        \label{fig:task1}
    \end{subfigure}
    \hfill
    \begin{subfigure}[t]{0.48\linewidth}
        \centering
        \includegraphics[width=\linewidth]{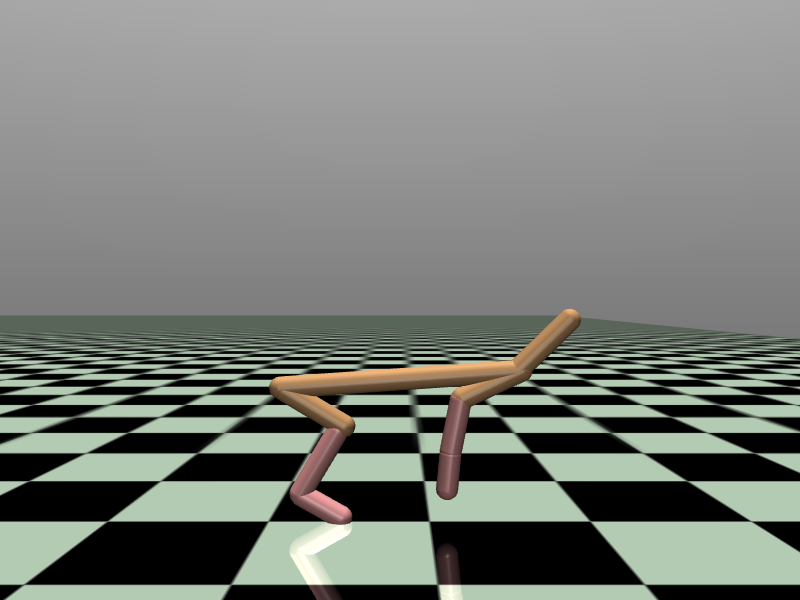}
        \caption{}
        \label{fig:task2}
    \end{subfigure}

    \vspace{0.5em}

    \begin{subfigure}[t]{0.48\linewidth}
        \centering
        \includegraphics[width=\linewidth]{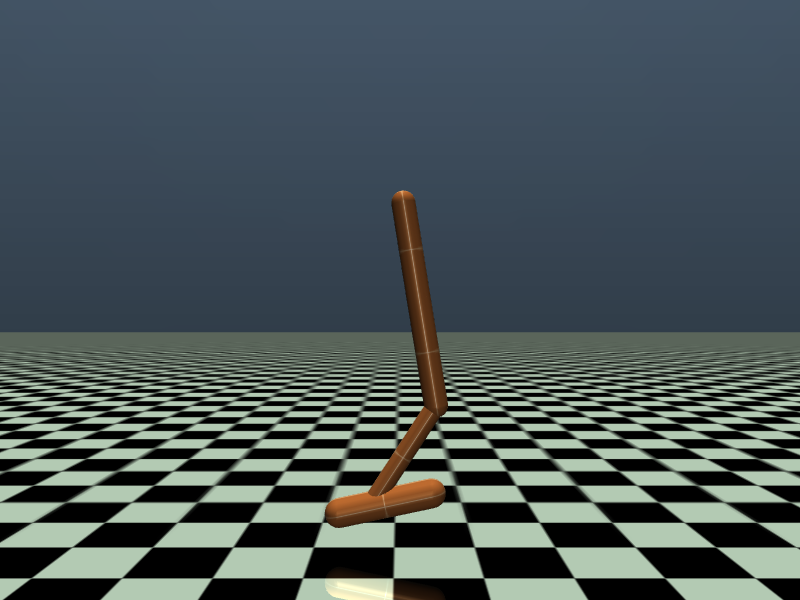}
        \caption{}
        \label{fig:task3}
    \end{subfigure}
    \hfill
    \begin{subfigure}[t]{0.48\linewidth}
        \centering
        \includegraphics[width=\linewidth]{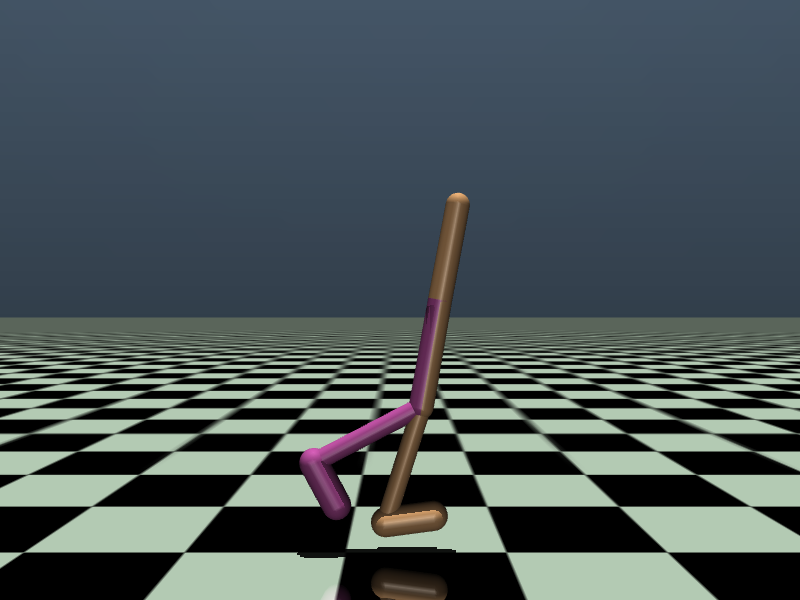}
        \caption{}
        \label{fig:task4}
    \end{subfigure}

    \caption{Visualization results on 4 MuJoCo tasks.}
    \label{mjco}
\end{figure}

We evaluate ROPI on 16 tasks from Meta-World  (Yu et al.
2020)  and four tasks from MuJoCo  (Todorov, Erez, and Tassa
2012). Below, we briefly describe the objective of each task, with the corresponding task scenarios illustrated in Figures~\ref{fig:metaworld} and~\ref{mjco}.

\paragraph{Meta-World}
\begin{itemize}
    \setlength{\itemsep}{0pt}
    \setlength{\parsep}{0pt}
    \setlength{\parskip}{0pt}
    \setlength{\topsep}{3pt}

    \item \textbf{Assembly:} Pick up a nut and place it into a peg.
    \item \textbf{Basketball:} Put the ball into the basketball hoop.
    \item \textbf{Bin-picking:} Pick an object from a bin and move it to the goal bin.
    \item \textbf{Box-close:} Close the box by moving its lid to the target position.
    \item \textbf{Button-press-wall:} Press a wall-mounted button.
    \item \textbf{Coffee-push:} Push a mug to the coffee-machine target.
    \item \textbf{Disassemble:} Remove a nut from a peg.
    \item \textbf{Door-open:} Open the door using the handle.
    \item \textbf{Drawer-open:} Pull the drawer open.
    \item \textbf{Faucet-close:} Turn the faucet handle to close it.
    \item \textbf{Hammer:} Use a hammer to drive a nail into a box.
    \item \textbf{Hand-insert:} Insert the robot hand into the target opening.
    \item \textbf{Plate-slide:} Slide a plate or puck to the target position.
    \item \textbf{Shelf-place:} Pick up an object and place it on a shelf.
    \item \textbf{Stick-push:} Grasp a stick and use it to push a box to a designated target position.
    \item \textbf{Window-open:} Slide the window open.
\end{itemize}

\paragraph{MuJoCo}
\begin{itemize}
    \setlength{\itemsep}{0pt}
    \setlength{\parsep}{0pt}
    \setlength{\parskip}{0pt}
    \setlength{\topsep}{3pt}

    \item \textbf{Ant:} Make a quadruped ant move forward efficiently.
    \item \textbf{HalfCheetah:} Make a planar cheetah run forward quickly.
    \item \textbf{Hopper:} Make a one-legged hopper move forward without falling.
    \item \textbf{Walker2d:} Make a two-legged walker move forward stably.
\end{itemize}

\subsection{Training and Evaluation Protocol}
\label{sec:evaluation_protocol}
We train all methods for two million environment steps on Meta-World and one million steps on MuJoCo, with evaluations conducted every $10{,}000$ and $5{,}000$ steps, respectively, over 10 episodes. Main results are aggregated over four random seeds, whereas the ablation, robustness analyses and hyperparameter sensitivity studies use three. Learning curves show the seed mean and one standard deviation and are smoothed using a seven-point moving average for visualization only; all quantitative results are computed from unsmoothed data. Final performance is measured at the last evaluation checkpoint. We report success rates on Meta-World and episodic returns on MuJoCo. Sample efficiency is measured by normalized area under the learning curve (AUC), computed over the common evaluation interval shared by all methods.

\subsection{Hyperparameter Settings}
Table~\ref{tab:hyperparameters} summarizes the default training and network configurations. Unless otherwise specified, these settings are fixed within each benchmark, and only the factor under study is varied in each ablation.

\begin{table}[ht]
    \centering
    \renewcommand{\arraystretch}{1.15}
    \begin{tabular*}{\linewidth}{
        @{\extracolsep{\fill}}
        l
        c
        @{}
    }
        \toprule
        \textbf{Parameter} & \textbf{Value} \\
        \midrule

        Adam learning rate
            & $10^{-4}$ \\
        Batch size
            & $512$ \\
        Discount factor $\gamma$
            & $0.90$ \\
        DrQ actor learning rate
            & $10^{-4}$ \\
        DrQ CNN features
            & $(32,32,32,32)$ \\
        DrQ CNN kernels
            & $(3,3,3,3)$ \\
        DrQ CNN output dimension
            & $(32,35,35)$ \\
        DrQ CNN padding
            & $\texttt{VALID}$ \\
        DrQ CNN strides
            & $(2,1,1,1)$ \\
        DrQ critic learning rate
            & $10^{-4}$ \\
        DrQ MLP size
            & $(1024,1024)$ \\
        DrQ policy update freq
            & $2$ \\
        DrQ replay buffer size
            & $1.5 \times 10^{5}$ \\
        Expert demo number $N_E$
            & $1$ \\
        Exploration noise
            & $\mathcal{N}(0,0.4)$ \\
        Image encoder
            & ResNet-50 \\
        Latent feature dimension
            & $50$ \\
        Pixel encoder
            & $4$-layer CNN \\
        Random seed steps
            & $10^{4}$ \\
        Target network $\tau$
            & $0.005$ \\
        Target policy smoothing
            & clip $0.5$ \\
        TD3 actor learning rate
            & $10^{-4}$ \\
        TD3 critic learning rate
            & $10^{-4}$ \\
        TD3 MLP size
            & $(256,256)$ \\
        TD3 policy update freq
            & $1$ \\
        TD3 replay buffer size
            & $10^{6}$ \\
        Total action steps
            & $10^{6}$ \\

        \bottomrule
    \end{tabular*}
    \caption{Hyperparameter settings.}
    \label{tab:hyperparameters}
\end{table}

\subsection{Computational Resources}
The Meta-World experiments were conducted on a workstation equipped with an NVIDIA GeForce RTX 4090 GPU and an Intel Xeon Platinum 8352V CPU. The MuJoCo experiments were performed using two hardware configurations: (1) an NVIDIA GeForce RTX 3090 GPU paired with an Intel Xeon Gold 6226R CPU, and (2) an NVIDIA GeForce RTX 3060 GPU paired with a 12th-generation Intel Core i7-12700H CPU.

\section{Additional Experimental Results}
\label{sec:additional_results}
This section first presents complete benchmark learning curves and per-task normalized AUCs. We then report ablations of the order-aware regularizers and periodic temporal prior, followed by robustness analyses under action-speed and observation-representation variations, an evaluation of the number of expert demonstrations, and hyperparameter-sensitivity studies.

\subsection{Complete Benchmark Results}
\begin{figure*}[!t]
    \centering
    \includegraphics[width=\textwidth,page=1]
    {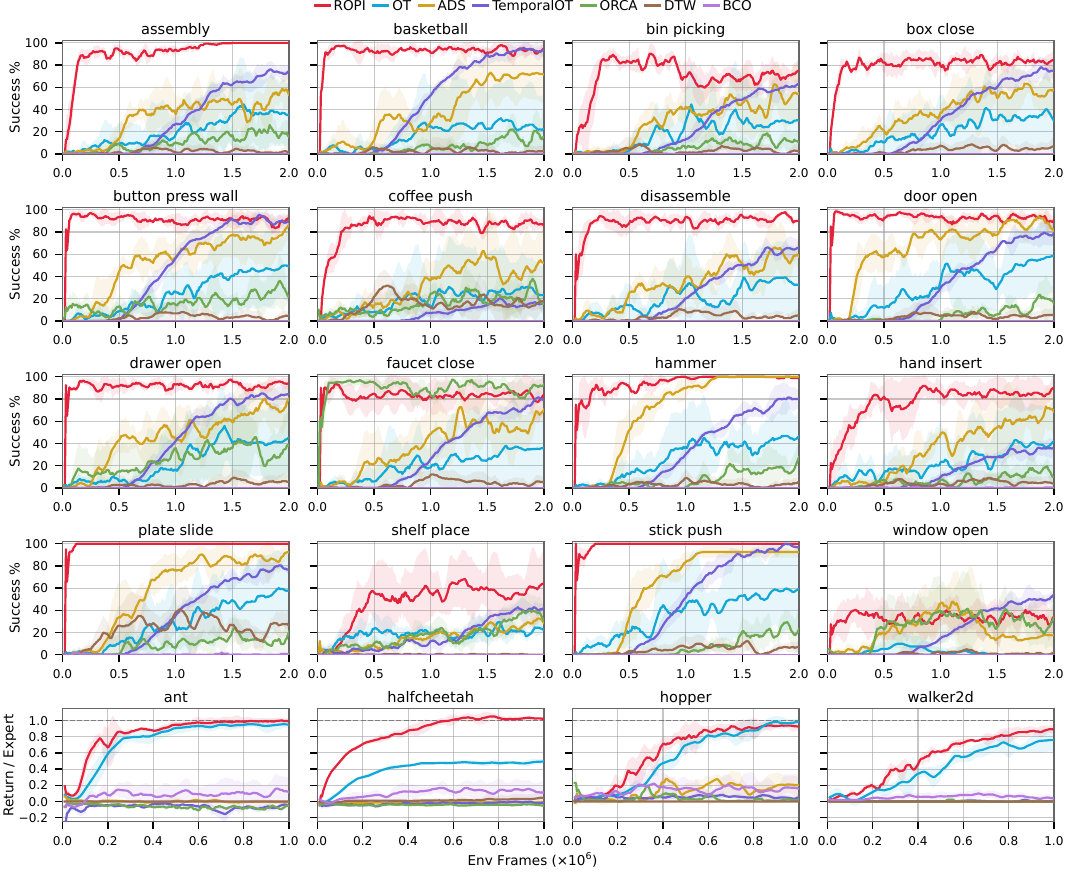}
    \caption{Complete learning curves on all 20 benchmark tasks, comprising 16 Meta-World manipulation tasks and four MuJoCo locomotion tasks. MuJoCo returns are normalized by the corresponding expert returns. Curves and shaded regions show the mean and one standard deviation over four random seeds.}
    \label{fig:complete_main_results}
\end{figure*}

Figure~\ref{fig:complete_main_results} presents learning curves on all 16 Meta-World and four MuJoCo tasks, while Table~\ref{tab:auc_results} reports the corresponding per-task AUC statistics. On Meta-World, ROPI ranks first or joint first in final success on 13 of 16 tasks and achieves the highest AUC on 15. Its average final success and AUC reach $87.2\%$ and $82.2\%$, respectively, substantially exceeding the strongest baseline results of $70.3\%$ for final success and $41.9\%$ for AUC. On MuJoCo, ROPI achieves the best final normalized return on three of four tasks and the highest AUC on all four, averaging $95.4\%$ in final return and $71.8\%$ in AUC, compared with OT's $79.5\%$ and $52.8\%$. On Basketball, Window-open, and Hopper, another method obtains a higher final value, but ROPI retains the highest AUC, demonstrating faster learning. Faucet-close is the only task on which ROPI does not lead in AUC. Overall, ROPI achieves the highest AUC on 19 of 20 tasks, confirming consistent sample-efficiency gains across both structured manipulation and periodic locomotion.

\begin{table*}[!t]
    \centering
    \footnotesize
    \setlength{\tabcolsep}{4.0pt}
    \begin{tabular}{lccccccc}
        \toprule
        Task & OT & ADS & TemporalOT & ORCA & DTW & BCO
        & \textbf{ROPI (Ours)} \\
        \midrule
        Assembly
            & 20.5 (21.9) & \underline{33.0 (9.4)} & 31.4 (4.0) & 10.2 (3.8) & 2.2 (1.9) & 0.0 (0.0) & \textbf{91.3 (1.8)} \\
        Basketball
            & 17.0 (22.9) & 38.2 (14.2) & \underline{47.5 (2.0)} & 6.1 (2.1) & 2.3 (2.4) & 0.0 (0.0) & \textbf{92.5 (2.0)} \\
        Bin-picking
            & 18.5 (19.0) & \underline{30.0 (10.9)} & 24.1 (1.1) & 5.9 (1.5) & 2.8 (2.8) & 0.0 (0.0) & \textbf{70.1 (6.1)} \\
        Box-close
            & 20.2 (20.3) & \underline{36.6 (10.2)} & 32.6 (3.3) & 0.0 (0.0) & 3.5 (3.1) & 0.0 (0.0) & \textbf{80.3 (2.7)} \\
        Button-press-wall
            & 24.8 (15.1) & \underline{52.5 (10.0)} & 48.6 (3.3) & 16.2 (6.3) & 3.2 (2.6) & 0.0 (0.0) & \textbf{90.7 (2.6)} \\
        Coffee-push
            & 18.4 (25.1) & \underline{30.8 (14.3)} & 6.8 (1.1) & 15.7 (2.8) & 14.7 (6.8) & 0.0 (0.0) & \textbf{84.4 (5.0)} \\
        Disassemble
            & 20.3 (19.4) & \underline{34.3 (8.5)} & 25.8 (1.7) & 0.0 (0.0) & 3.8 (2.4) & 0.0 (0.0) & \textbf{88.4 (3.8)} \\
        Door-open
            & 30.1 (20.7) & \underline{66.8 (6.6)} & 33.2 (0.8) & 5.3 (1.5) & 3.6 (3.4) & 0.0 (0.0) & \textbf{92.8 (1.9)} \\
        Drawer-open
            & 23.5 (17.4) & \underline{45.8 (12.6)} & 40.8 (2.9) & 24.7 (24.0) & 2.9 (2.5) & 0.0 (0.0) & \textbf{91.4 (1.2)} \\
        Faucet-close
            & 20.1 (24.6) & 37.8 (16.1) & 32.0 (0.8) & \textbf{90.3 (2.9)} & 3.7 (2.6) & 0.0 (0.0) & \underline{83.2 (11.1)} \\
        Hammer
            & 26.6 (16.5) & \underline{70.9 (3.3)} & 34.1 (2.7) & 7.4 (4.0) & 2.9 (1.8) & 0.0 (0.0) & \textbf{94.1 (1.6)} \\
        Hand-insert
            & 21.5 (22.8) & \underline{34.5 (10.3)} & 14.0 (1.6) & 6.3 (1.5) & 3.8 (2.9) & 0.1 (0.1) & \textbf{77.0 (12.3)} \\
        Plate-slide
            & 28.0 (19.7) & \underline{58.8 (3.6)} & 35.7 (1.9) & 8.7 (3.2) & 22.9 (8.0) & 0.2 (0.2) & \textbf{99.0 (0.1)} \\
        Shelf-place
            & \underline{18.3 (5.1)} & 15.3 (1.4) & 17.1 (1.8) & 17.3 (3.1) & 0.3 (0.1) & 0.0 (0.0) & \textbf{47.9 (18.2)} \\
        Stick-push
            & 35.4 (24.0) & \underline{63.3 (3.9)} & 48.1 (3.7) & 7.0 (2.4) & 4.5 (2.6) & 0.0 (0.0) & \textbf{98.6 (0.3)} \\
        Window-open
            & 2.5 (2.8) & 21.5 (13.3) & 20.6 (2.1) & \underline{24.9 (15.9)} & 1.0 (1.0) & 0.0 (0.0) & \textbf{33.1 (12.8)} \\
        \midrule
        Meta-World Average
            & 21.6 & \underline{41.9} & 30.8 & 15.4 & 4.9 & 0.0 & \textbf{82.2} \\
        \midrule
        Ant
            & \underline{75.6 (4.4)} & 0.1 (1.8) & \(-6.7\) (1.6) & \(-6.3\) (0.2) & 0.0 (0.0) & 8.1 (10.3) & \textbf{84.1 (4.4)} \\
        HalfCheetah
            & \underline{39.3 (1.5)} & \(-1.5\) (1.5) & \(-2.6\) (0.7) & \(-4.2\) (0.0) & 1.4 (2.9) & 10.4 (7.3) & \textbf{85.7 (3.1)} \\
        Hopper
            & \underline{55.0 (4.8)} & 12.8 (5.2) & 5.4 (1.1) & 3.7 (0.9) & 0.0 (0.0) & 14.1 (10.6) & \textbf{63.0 (6.6)} \\
        Walker2d
            & \underline{41.1 (4.3)} & \(-0.2\) (0.2) & 0.4 (0.4) & 0.1 (0.1) & 0.0 (0.0) & 5.4 (2.8) & \textbf{54.4 (3.1)} \\
        \midrule
        MuJoCo Average
            & \underline{52.8} & 2.8 & \(-0.9\) & \(-1.7\) & 0.4 & 9.5 & \textbf{71.8} \\
        \bottomrule
    \end{tabular}
    \caption{Normalized AUC (\%) over four seeds, computed from unsmoothed curves over the common evaluation interval and reported as mean (standard deviation). Average rows are benchmark-wise macro-means; MuJoCo returns are normalized by expert returns. Best and second-best values are bolded and underlined.}
    \label{tab:auc_results}
\end{table*}

\subsection{Component Ablation}
\label{sec:complete_component_ablation}

\paragraph{Order-aware regularizers.} 
We perform component ablations across three Meta-World and two MuJoCo tasks. We compare full ROPI against three variants: removing the inverse-difference moment $\mathcal{I}(T)$, replacing structured KL regularization with standard entropy, and discarding both terms to recover entropic OT. Figure~\ref{fig:component_ablation} shows that full ROPI achieves the highest AUC on all five tasks and the best or joint-best final performance on four. Removing $\mathcal{I}(T)$ degrades performance, especially for tasks with rigid temporal constraints, verifying the value of explicit relative-order guidance. Substituting the structured KL term with plain entropy incurs even larger losses, as basic entropy only smooths transport plans without prioritizing temporally consistent matches. Entropic OT performs worst overall; its advantage on Hopper’s final return comes alongside substantially lower AUC, revealing inferior sample efficiency.

\begin{figure*}[!t]
    \centering
    \includegraphics[width=\textwidth,page=2]
    {appendix-figures-refined.pdf}
    \caption{Complete component-ablation learning curves on three Meta-World tasks and two MuJoCo tasks. Full ROPI is compared with variants that remove the inverse-difference moment $\mathcal{I}(T)$, replace structured KL regularization with standard entropy, or remove both components to recover entropic OT. Full ROPI achieves the highest normalized AUC on all five tasks and the best or joint-best final performance on four. Curves and shaded regions show the mean and one standard deviation over three random seeds; MuJoCo returns are normalized by the corresponding expert returns.}
    \label{fig:component_ablation}
\end{figure*}

Collectively, these outcomes highlight the complementary roles of the two regularizers. The inverse-difference moment enforces temporal ordering preferences, while the structured KL prior encodes flexible asynchronous matching. Neither component alone recovers full performance, and their joint regularization enables both high asymptotic returns and fast convergence.

\begin{center}
    \includegraphics[width=\linewidth,page=3]
        {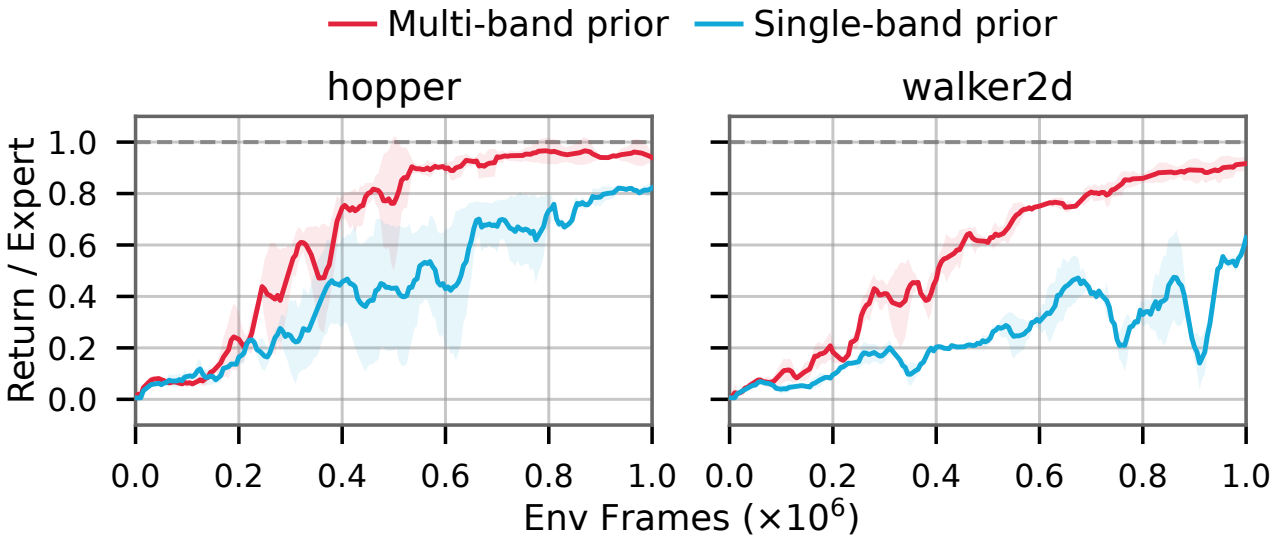}
    \captionof{figure}{Effect of the periodic multi-band temporal prior on Hopper and Walker2d.}
    \label{fig:periodic_prior_ablation}
\end{center}

\begin{center}
    \includegraphics[width=\linewidth,page=4]
    {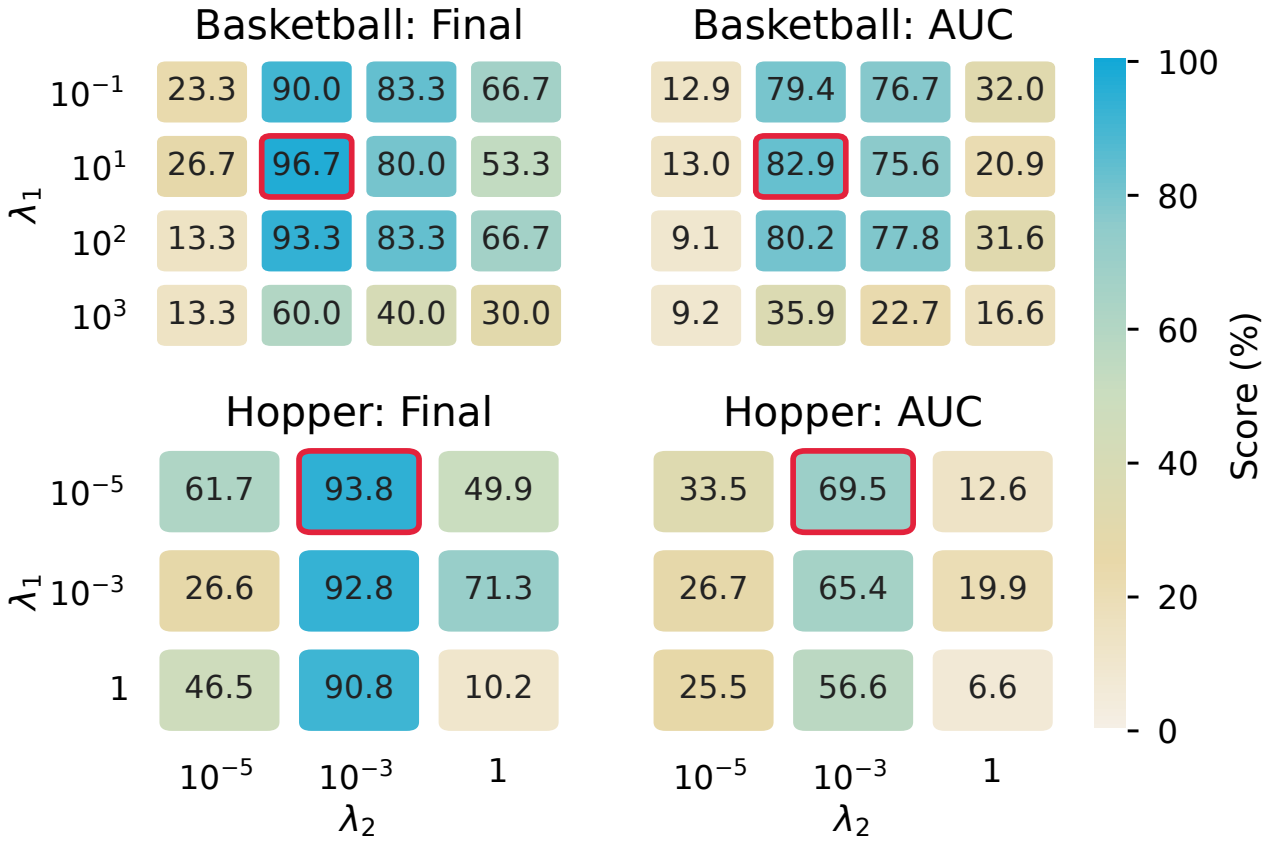}
    \captionof{figure}{Sensitivity to $\lambda_1$ and $\lambda_2$ on Basketball (top) and Hopper (bottom). Cells report final success rate on Basketball, final normalized return on Hopper, or normalized AUC; outlined cells indicate the best configuration in each panel. Both tasks favor an intermediate $\lambda_2$, while $\lambda_1$ admits a broader effective range once $\lambda_2$ is appropriately scaled.}
    \label{fig:lambda_sensitivity}
\end{center}

\paragraph{Periodic temporal prior.}
To isolate the contribution of the periodic extension, we compare the multi-band temporal prior in Eq.19 with the standard single-band prior in Eq.10 on Hopper and Walker2d. The single-band prior favors correspondences near the main diagonal, whereas the multi-band prior additionally captures phase-equivalent transitions across motion cycles. All other settings are kept unchanged. As shown in Figure~\ref{fig:periodic_prior_ablation}, the multi-band prior improves final normalized return from $83.5\%$ to $92.8\%$ on Hopper and from $65.2\%$ to $91.6\%$ on Walker2d. The corresponding normalized AUC increases from $44.0\%$ to $65.4\%$ and from $24.1\%$ to $55.3\%$, respectively. These consistent gains in both final performance and convergence speed verify that explicitly modeling cross-cycle phase equivalence is important for periodic behaviors.

\subsection{Robustness Analyses}

\begin{figure*}[!t]
    \centering
    \includegraphics[width=\textwidth,page=5]
    {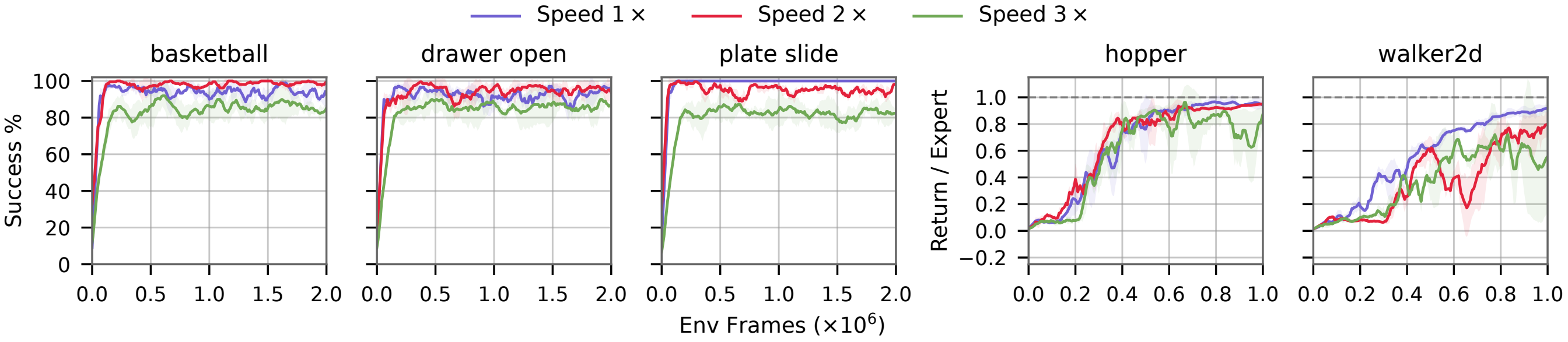}
    \caption{Performance of ROPI under different action-speed multipliers on three Meta-World and two MuJoCo tasks. ROPI achieves consistently strong performance across varying execution speeds, demonstrating its robustness to temporal misalignment without requiring frame-level synchronization.}
    \label{fig:action_speed_ablation}
\end{figure*}

\paragraph{Action-speed variation.}
We evaluate ROPI with action-speed multipliers of $1\times$, $2\times$, and $3\times$ on three Meta-World and two MuJoCo tasks. As shown in Figure~\ref{fig:action_speed_ablation}, ROPI is robust to moderate speed variation on Meta-World: increasing speed from $1\times$ to $2\times$ yields comparable average final success rates ($96.7\%$ versus $97.8\%$) and slightly improves AUC from $94.3\%$ to $95.0\%$. On MuJoCo, Hopper remains similarly robust at $2\times$ speed, whereas Walker2d is more sensitive, changing the task-averaged final normalized return and AUC from $92.5\%$ and $60.3\%$ to $89.7\%$ and $52.0\%$. At $3\times$ speed, performance decreases more substantially on both benchmarks, with the corresponding metrics falling to $85.6\%$ and $81.9\%$ on Meta-World and $73.7\%$ and $47.8\%$ on MuJoCo. Overall, ROPI accommodates moderate execution-rate differences, while extreme acceleration and task-dependent periodic dynamics remain challenging.

\begin{figure*}[!t]
    \centering
    \includegraphics[width=\textwidth,page=6]
    {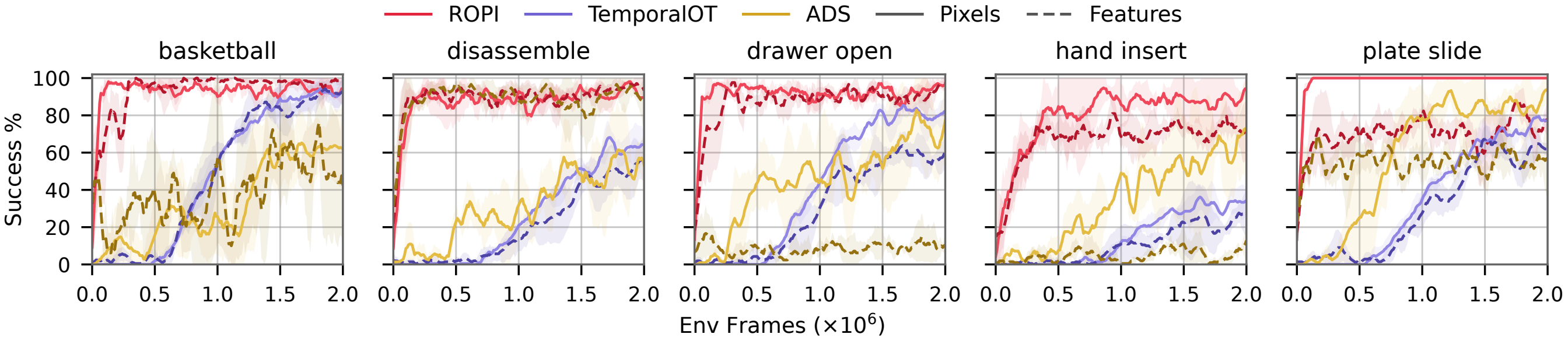}
    \caption{Comparison of pixel- and feature-based transport costs on five Meta-World tasks. Solid and dashed lines denote pixel- and feature-based costs, respectively. ROPI converges rapidly and consistently outperforms TemporalOT and ADS under both representations, showing that its advantage is not tied to a particular observation representation.}
    \label{fig:feature_pixel_ablation}
\end{figure*}

\paragraph{Observation representation.}
We further compare pixel-based transport costs against feature-based costs extracted via a fixed pretrained ResNet-50 encoder (He et al. 2016) on five Meta-World tasks, with TemporalOT and ADS as baselines. As shown in Figure~\ref{fig:feature_pixel_ablation}, ROPI converges rapidly under both representations. With feature-based costs, it achieves the highest final success rate and normalized AUC on all five tasks, averaging $88.7\%$ and $81.5\%$, respectively, compared with $60.7\%$ and $27.5\%$ for TemporalOT and $42.0\%$ and $39.1\%$ for ADS. Although switching from pixels to features reduces ROPI's corresponding averages from $95.3\%$ and $90.0\%$, it remains the best-performing method on every task. These results show that ROPI's advantage is robust across observation representations, although their absolute performance remains task dependent.

\begin{figure*}[!t]
    \centering
    \includegraphics[width=\textwidth,page=7]
    {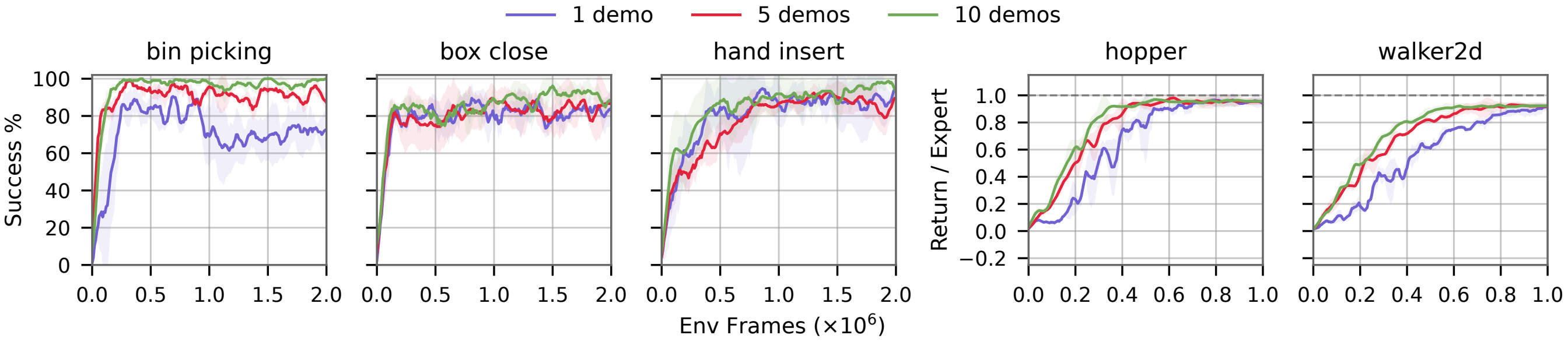}
    \caption{Effect of the number of expert demonstrations on ROPI across three Meta-World and two MuJoCo tasks. Additional demonstrations generally accelerate convergence and improve final performance, with particularly clear gains on Bin-picking and the MuJoCo tasks. The smaller improvements on tasks that already perform well with one demonstration indicate that the benefit depends on whether additional trajectories provide complementary coverage of task progress.}
    \label{fig:num_expert_demonstrations}
\end{figure*}

\paragraph{Effect of Demonstration Quantity}
To study how demonstration quantity affects ROPI, we train it with 1, 5, and 10 expert trajectories on three Meta-World and two MuJoCo tasks while keeping all other settings fixed. As shown in Figure~\ref{fig:num_expert_demonstrations}, the average Meta-World final success rate increases from $83.3\%$ with one demonstration to $87.8\%$ and $92.2\%$ with 5 and 10 demonstrations, while the corresponding AUC improves from $76.6\%$ to $82.2\%$ and $88.2\%$. The largest gain occurs on Bin-picking, where 10 demonstrations raise the final success rate from $73.3\%$ to $100.0\%$ and the AUC from $70.7\%$ to $94.9\%$. On MuJoCo, final performance is already close to saturation and changes only slightly from $92.2\%$ to $93.7\%$ and $94.0\%$, whereas the average AUC increases substantially from $60.4\%$ to $72.4\%$ and $75.9\%$. Thus, additional demonstrations primarily accelerate learning by providing broader coverage of task progress, although the gains remain task dependent and need not be monotonic at every intermediate count.

\subsection{Hyperparameter Sensitivity}
\label{app:param}
To assess whether ROPI relies on narrowly tuned hyperparameters, we examine the regularization coefficients $(\lambda_1,\lambda_2)$ and temporal-prior bandwidth $\sigma$.

\begin{figure*}[!t]
    \centering
    \includegraphics[width=\textwidth,page=8]
    {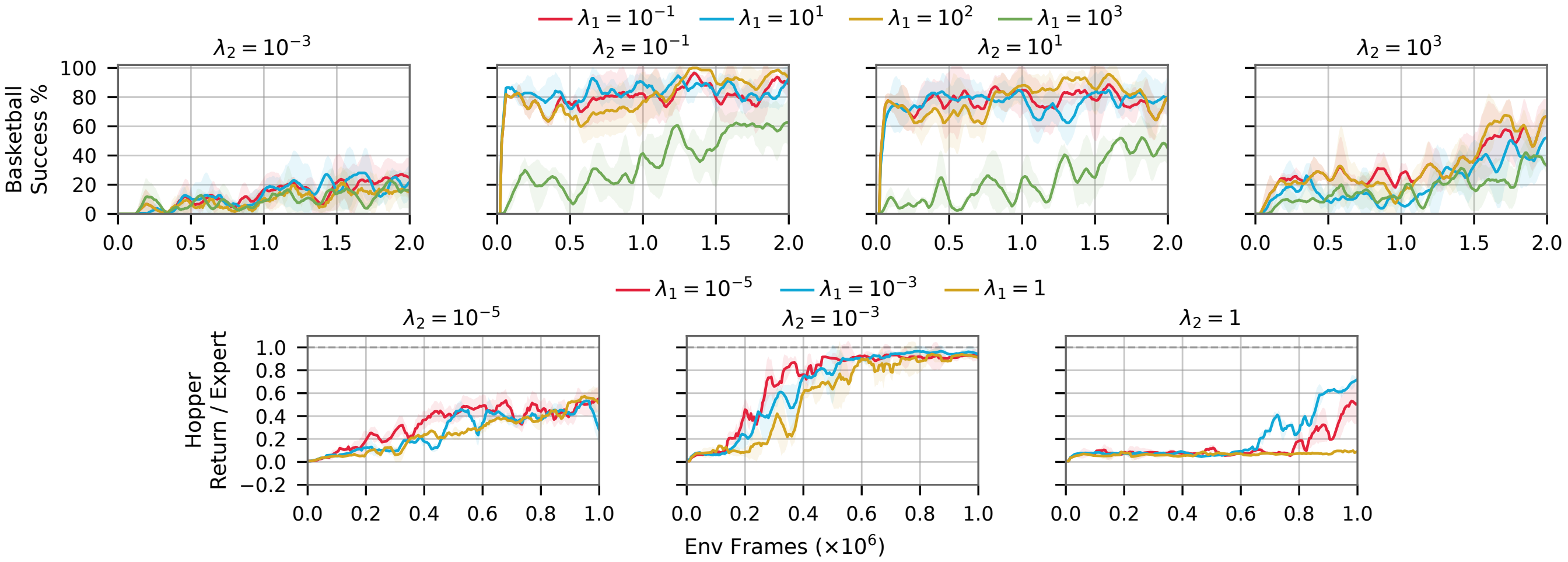}
    \caption{Learning curves for the coefficient-sensitivity analysis on Basketball (top) and Hopper (bottom). Within each panel, $\lambda_2$ is fixed and colors denote different $\lambda_1$ values. Performance remains strong across a broad range of $\lambda_1$ when $\lambda_2$ is appropriately scaled, whereas excessively small or large $\lambda_2$ slows or impairs learning.}
    \label{fig:lambda_sensitivity_curves}
\end{figure*}

\paragraph{Regularization coefficients.}
Figure~\ref{fig:lambda_sensitivity} presents final-performance and AUC heatmaps, and Figure~\ref{fig:lambda_sensitivity_curves} displays learning curves for $\lambda_1,\lambda_2$ grid search on Basketball and Hopper. For Basketball ($\lambda_1\in\{10^{-1},10^{1},10^{2},10^{3}\}$, $\lambda_2\in\{10^{-3},10^{-1},10^{1},10^{3}\}$), $\lambda_2=10^{-1}$ supports stable high performance for $\lambda_1=10^{-1},10^1,10^2$ ($90.0$–$96.7\%$ success, $79.4$–$82.9\%$ AUC). Large $\lambda_1=10^3$ impairs training, and extreme $\lambda_2=10^{-3},10^3$ limit peak AUC to only $13.0\%$ and $32.0\%$. For Hopper ($\lambda_1,\lambda_2\in\{10^{-5},10^{-3},1\}$), the optimal pair $(\lambda_1,\lambda_2)=(10^{-5},10^{-3})$ hits $93.8\%$ return and $69.5\%$ AUC; our default $(10^{-3},10^{-3})$ achieves comparable results ($92.8\%$, $65.4\%$). Shifting $\lambda_2$ away from $10^{-3}$ causes sharp performance drops. Learning curves validate that properly tuned $\lambda_2$ enables robust performance across a wide $\lambda_1$ range, while inappropriate $\lambda_2$ slows convergence. Overall, ROPI tolerates considerable $\lambda_1$ variation with well-set $\lambda_2$ but is sensitive to $\lambda_2$ magnitude, which validates our benchmark-specific regularization coefficients in main experiments.

\begin{figure*}[!t]
    \centering
    \includegraphics[width=\textwidth,page=9]{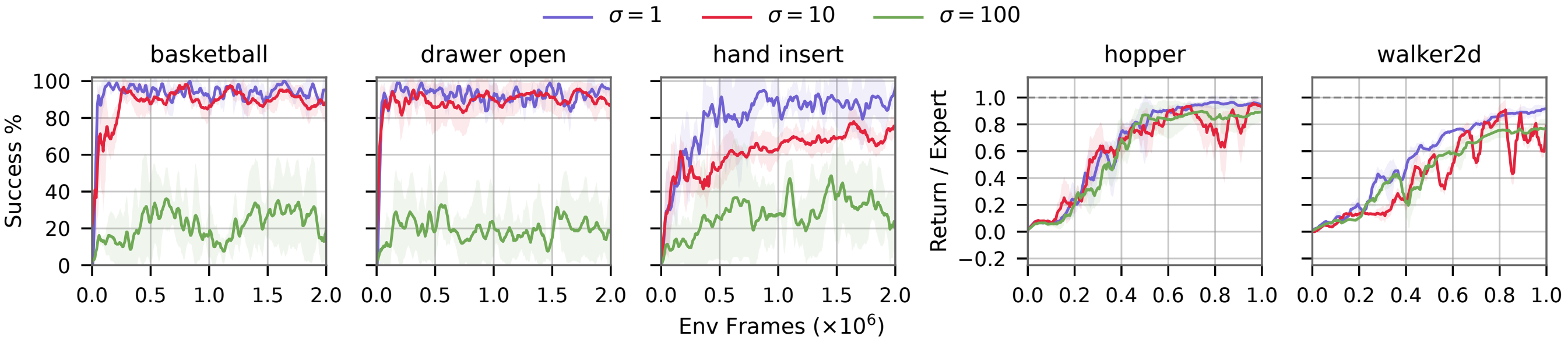}
    \caption{Sensitivity of ROPI to the temporal-prior bandwidth $\sigma$ on three Meta-World and two MuJoCo tasks. The default $\sigma=1$ provides consistently strong final performance and the highest overall sample efficiency. An excessively large bandwidth substantially degrades performance on Meta-World and slows learning on MuJoCo, indicating that an overly diffuse prior weakens temporal guidance.}
    \label{fig:sigma_sensitivity}
\end{figure*}

\paragraph{Prior bandwidth.}
We evaluate $\sigma\in\{1,10,100\}$ on three Meta-World and two MuJoCo tasks, as shown in Figure~\ref{fig:sigma_sensitivity}. On Meta-World, the default $\sigma=1$ achieves the highest final success rate and normalized AUC on all three tasks, averaging $95.6\%$ and $88.1\%$, respectively. Increasing $\sigma$ to 10 reduces these metrics to $84.4\%$ and $79.4\%$, while $\sigma=100$ causes a sharp decline to $21.1\%$ and $22.9\%$. On MuJoCo, $\sigma=10$ yields a higher average final normalized return than $\sigma=1$ ($95.1\%$ versus $92.5\%$), but a substantially lower AUC ($51.5\%$ versus $60.3\%$); $\sigma=100$ obtains $83.3\%$ final return and $52.3\%$ AUC. These results show that an overly broad prior weakens temporal guidance, whereas $\sigma=1$ provides the best overall balance between final performance and sample efficiency across both task domains.

%% file: refs.bib
@inproceedings{todorov2012mujoco,
  author       = {Todorov, Emanuel and Erez, Tom and Tassa, Yuval},
  title        = {Mujoco: A physics engine for model-based control},
  booktitle    = {2012 Institute of Electrical and Electronics Engineers/Robotics Society of Japan International Conference on Intelligent Robots and Systems},
  pages        = {5026--5033},
  year         = {2012},
  organization = {Institute of Electrical and Electronics Engineers},
}

@inproceedings{yu2020meta,
  author       = {Yu, Tianhe and Quillen, Deirdre and He, Zhanpeng and Julian, Ryan and Hausman, Karol and Finn, Chelsea and Levine, Sergey},
  title        = {Meta-world: A benchmark and evaluation for multi-task and meta reinforcement learning},
  booktitle    = {Conference on Robot Learning},
  pages        = {1094--1100},
  year         = {2020},
  organization = {Proceedings of Machine Learning Research},
}

@inproceedings{torabi2018generative,
  author    = {Torabi, Faraz and Warnell, Garrett and Stone, Peter},
  title     = {Generative adversarial imitation from observation},
  booktitle = {Imitation, Intent, and Interaction Workshop at the Thirty-Sixth International Conference on Machine Learning},
  year      = {2019},
}

@article{huang2024diffusion,
  author  = {Huang, Bo-Ruei and Yang, Chun-Kai and Lai, Chun-Mao and Wu, Dai-Jie and Sun, Shao-Hua},
  title   = {Diffusion imitation from observation},
  journal = {Advances in Neural Information Processing Systems},
  volume  = {37},
  pages   = {137190--137217},
  year    = {2024},
}

@inproceedings{ma2022versatile,
  author       = {Ma, Yecheng and Shen, Andrew and Jayaraman, Dinesh and Bastani, Osbert},
  title        = {Versatile offline imitation from observations and examples via regularized state-occupancy matching},
  booktitle    = {International Conference on Machine Learning},
  pages        = {14639--14663},
  year         = {2022},
  organization = {Proceedings of Machine Learning Research},
}

@article{kim2022lobsdice,
  author  = {Kim, Geon-Hyeong and Lee, Jongmin and Jang, Youngsoo and Yang, Hongseok and Kim, Kee-Eung},
  title   = {Lobsdice: Offline learning from observation via stationary distribution correction estimation},
  journal = {Advances in Neural Information Processing Systems},
  volume  = {35},
  pages   = {8252--8264},
  year    = {2022},
}

@inproceedings{yan2024offline,
  author       = {Yan, Kai and Schwing, Alex and Wang, Yu-Xiong},
  title        = {Offline Imitation from Observation via Primal Wasserstein State Occupancy Matching},
  booktitle    = {International Conference on Machine Learning},
  pages        = {55814--55838},
  year         = {2024},
  organization = {Proceedings of Machine Learning Research},
}

@article{changimitation,
  author  = {Chang, Wei-Di and Fujimoto, Scott and Meger, David and Dudek, Gregory},
  title   = {Imitation Learning from Observation through Optimal Transport},
  journal = {Reinforcement Learning Journal},
  volume  = {4},
  pages   = {1911--1923},
  year    = {2024},
}

@inproceedings{dadashiprimal,
  author    = {Dadashi, Robert and Hussenot, Leonard and Geist, Matthieu and Pietquin, Olivier},
  title     = {Primal Wasserstein Imitation Learning},
  booktitle = {International Conference on Learning Representations},
  year      = {2021},
}

@inproceedings{torabi2018behavioral,
  author       = {Torabi, Faraz and Warnell, Garrett and Stone, Peter},
  title        = {Behavioral Cloning from Observation},
  booktitle    = {Proceedings of the Twenty-Seventh International Joint Conference on Artificial Intelligence},
  pages        = {4950--4957},
  year         = {2018},
  organization = {International Joint Conferences on Artificial Intelligence Organization},
}

@article{zare2024survey,
  author    = {Zare, Maryam and Kebria, Parham M and Khosravi, Abbas and Nahavandi, Saeid},
  title     = {A survey of imitation learning: Algorithms, recent developments, and challenges},
  journal   = {IEEE Transactions on Cybernetics},
  volume    = {54},
  number    = {12},
  pages     = {7173--7186},
  year      = {2024},
  publisher = {Institute of Electrical and Electronics Engineers},
}

@inproceedings{su2017order,
  author    = {Su, Bing and Hua, Gang},
  title     = {Order-preserving wasserstein distance for sequence matching},
  booktitle = {Proceedings of the Institute of Electrical and Electronics Engineers/Computer Vision Foundation Conference on Computer Vision and Pattern Recognition},
  pages     = {1049--1057},
  year      = {2017},
}

@article{pham2026iostom,
  author  = {Pham, Quang Anh and Brahmanage, Janaka and Mai, Tien and Kumar, Akshat},
  title   = {IOSTOM: Offline Imitation Learning from Observations via State Transition Occupancy Matching},
  journal = {Advances in Neural Information Processing Systems},
  volume  = {38},
  
    year    = {2025},
}

@inproceedings{luo2023optimal,
  author       = {Luo, Y and Jiang, Z and Cohen, S and Grefenstette, E and Deisenroth, MP},
  title        = {Optimal Transport for Offline Imitation Learning},
  booktitle    = {Eleventh International Conference on Learning Representations},
  volume       = {11},
  year         = {2023},
  organization = {OpenReview.net},
}

@article{yang2019imitation,
  author  = {Yang, Chao and Ma, Xiaojian and Huang, Wenbing and Sun, Fuchun and Liu, Huaping and Huang, Junzhou and Gan, Chuang},
  title   = {Imitation learning from observations by minimizing inverse dynamics disagreement},
  journal = {Advances in neural information processing systems},
  volume  = {32},
  year    = {2019},
}

@inproceedings{edwards2019imitating,
  author       = {Edwards, Ashley and Sahni, Himanshu and Schroecker, Yannick and Isbell, Charles},
  title        = {Imitating latent policies from observation},
  booktitle    = {International Conference on Machine Learning},
  pages        = {1755--1763},
  year         = {2019},
  organization = {Proceedings of Machine Learning Research},
}

@inproceedings{liu2025timerewarder,
  author    = {Liu, Yuyang and Wen, Chuan and Hu, Yihang and Jayaraman, Dinesh and Gao, Yang},
  title     = {TimeRewarder: Learning Dense Reward from Passive Videos via Frame-wise Temporal Distance},
  booktitle = {Proceedings of the Forty-Third International Conference on Machine Learning},
  year      = {2026},
  volume    = {306},
  series    = {Proceedings of Machine Learning Research},
  pages     = {79029--79049},
  publisher = {PMLR},
  note      = {Spotlight presentation},
}

@inproceedings{huey2025imitation,
  author       = {Huey, William and Wang, Huaxiaoyue and Wu, Anne and Artzi, Yoav and Choudhury, Sanjiban},
  title        = {Imitation Learning from a Single Temporally Misaligned Video},
  booktitle    = {International Conference on Machine Learning},
  pages        = {26283--26310},
  year         = {2025},
  organization = {Proceedings of Machine Learning Research},
}

@inproceedings{raychaudhuri2021cross,
  author       = {Raychaudhuri, Dripta S and Paul, Sujoy and Vanbaar, Jeroen and Roy-Chowdhury, Amit K},
  title        = {Cross-domain imitation from observations},
  booktitle    = {International Conference on Machine Learning},
  pages        = {8902--8912},
  year         = {2021},
  organization = {Proceedings of Machine Learning Research},
}

@article{lee2021generalizable,
  author  = {Lee, Youngwoon and Szot, Andrew and Sun, Shao-Hua and Lim, Joseph J},
  title   = {Generalizable imitation learning from observation via inferring goal proximity},
  journal = {Advances in neural information processing systems},
  volume  = {34},
  pages   = {16118--16130},
  year    = {2021},
}

@article{fu2024robot,
  author  = {Fu, Yuwei and Zhang, Haichao and Wu, Di and Xu, Wei and Boulet, Benoit},
  title   = {Robot policy learning with temporal optimal transport reward},
  journal = {Advances in Neural Information Processing Systems},
  volume  = {37},
  pages   = {122078--122103},
  year    = {2024},
}

@inproceedings{liu2024imitation,
  author    = {Liu, Yuyang and Dong, Weijun and Hu, Yingdong and Wen, Chuan and Yin, Zhao-Heng and Zhang, Chongjie and Gao, Yang},
  title     = {Imitation learning from observation with automatic discount scheduling},
  booktitle = {International Conference on Learning Representations},
  
  
  year      = {2024},
}

@misc{bobrin2024align,
  author        = {Bobrin, Maksim and Buzun, Nazar and Krylov, Dmitrii and Dylov, Dmitry V},
  title         = {Align your intents: Offline imitation learning via optimal transport},
  year          = {2024},
  eprint        = {2402.13037},
  archivePrefix = {arXiv},
}

@inproceedings{haldar2023watch,
  author       = {Haldar, Siddhant and Mathur, Vaibhav and Yarats, Denis and Pinto, Lerrel},
  title        = {Watch and match: Supercharging imitation with regularized optimal transport},
  booktitle    = {Conference on Robot Learning},
  pages        = {32--43},
  year         = {2023},
  organization = {Proceedings of Machine Learning Research},
}

@book{villani2009optimal,
  author    = {Villani, C{\'e}dric},
  title     = {Optimal transport: old and new},
  volume    = {338},
  year      = {2009},
  publisher = {Springer},
}

@inproceedings{sun2019provably,
  author       = {Sun, Wen and Vemula, Anirudh and Boots, Byron and Bagnell, Drew},
  title        = {Provably efficient imitation learning from observation alone},
  booktitle    = {International Conference on Machine Learning},
  pages        = {6036--6045},
  year         = {2019},
  organization = {Proceedings of Machine Learning Research},
}

@inproceedings{xu2023xskill,
  author       = {Xu, Mengda and Xu, Zhenjia and Chi, Cheng and Veloso, Manuela and Song, Shuran},
  title        = {{XSkill}: Cross Embodiment Skill Discovery},
  booktitle    = {Conference on Robot Learning},
  pages        = {3536--3555},
  volume       = {229},
  series       = {Proceedings of Machine Learning Research},
  year         = {2023},
  publisher    = {PMLR},
}

@inproceedings{punamiya2025egobridge,
  author    = {Punamiya, Ryan and Patel, Dhruv and Aphiwetsa, Patcharapong and Kuppili, Pranav and Zhu, Lawrence Y and Kareer, Simar and Hoffman, Judy and Xu, Danfei},
  title     = {{EgoBridge}: Domain Adaptation for Generalizable Imitation from Egocentric Human Data},
  booktitle = {Advances in Neural Information Processing Systems},
  volume    = {38},
  year      = {2025},
}

@inproceedings{yarats2022mastering,
  author    = {Yarats, Denis and Fergus, Rob and Lazaric, Alessandro and Pinto, Lerrel},
  title     = {Mastering Visual Continuous Control: Improved Data-Augmented Reinforcement Learning},
  booktitle = {International Conference on Learning Representations},
  year      = {2022},
}

@article{pavse2020ridm,
  author    = {Pavse, Brahma S and Torabi, Faraz and Hanna, Josiah and Warnell, Garrett and Stone, Peter},
  title     = {Ridm: Reinforced inverse dynamics modeling for learning from a single observed demonstration},
  journal   = {IEEE Robotics and Automation Letters},
  volume    = {5},
  number    = {4},
  pages     = {6262--6269},
  year      = {2020},
  publisher = {Institute of Electrical and Electronics Engineers},
}

@inproceedings{liustate,
  author    = {Liu, Fangchen and Ling, Zhan and Mu, Tongzhou and Su, Hao},
  title     = {State Alignment-based Imitation Learning},
  booktitle = {International Conference on Learning Representations},
  year      = {2020},
}

@article{zhu2020off,
  author  = {Zhu, Zhuangdi and Lin, Kaixiang and Dai, Bo and Zhou, Jiayu},
  title   = {Off-policy imitation learning from observations},
  journal = {Advances in neural information processing systems},
  volume  = {33},
  pages   = {12402--12413},
  year    = {2020},
}

@inproceedings{li2023mahalo,
  author       = {Li, Anqi and Boots, Byron and Cheng, Ching-An},
  title        = {Mahalo: Unifying offline reinforcement learning and imitation learning from observations},
  booktitle    = {International Conference on Machine Learning},
  pages        = {19360--19384},
  year         = {2023},
  organization = {Proceedings of Machine Learning Research},
}

@inproceedings{sikchi2025dual,
  author       = {Sikchi, Harshit and Chuck, Caleb and Zhang, Amy and Niekum, Scott},
  title        = {A Dual Approach to Imitation Learning from Observations with Offline Datasets},
  booktitle    = {Conference on Robot Learning},
  pages        = {1125--1147},
  volume       = {270},
  series       = {Proceedings of Machine Learning Research},
  year         = {2025},
  publisher    = {PMLR},
}

@inproceedings{yang2024rank2reward,
  author       = {Yang, Daniel and Tjia, Davin and Berg, Jacob and Damen, Dima and Agrawal, Pulkit and Gupta, Abhishek},
  title        = {Rank2reward: Learning shaped reward functions from passive video},
  booktitle    = {2024 Institute of Electrical and Electronics Engineers International Conference on Robotics and Automation},
  pages        = {2806--2813},
  year         = {2024},
  organization = {Institute of Electrical and Electronics Engineers},
}

@inproceedings{fujimoto2018addressing,
  author       = {Fujimoto, Scott and Hoof, Herke and Meger, David},
  title        = {Addressing function approximation error in actor-critic methods},
  booktitle    = {International Conference on Machine Learning},
  pages        = {1587--1596},
  year         = {2018},
  organization = {Proceedings of Machine Learning Research},
}

@article{cuturi2013sinkhorn,
  author  = {Cuturi, Marco},
  title   = {Sinkhorn distances: Lightspeed computation of optimal transport},
  journal = {Advances in neural information processing systems},
  volume  = {26},
  year    = {2013},
}

@article{sinkhorn1967concerning,
  author    = {Sinkhorn, Richard and Knopp, Paul},
  title     = {Concerning nonnegative matrices and doubly stochastic matrices},
  journal   = {Pacific Journal of Mathematics},
  volume    = {21},
  number    = {2},
  pages     = {343--348},
  year      = {1967},
  publisher = {Mathematical Sciences Publishers},
}

@inproceedings{cohen2021aligning,
  author       = {Cohen, Samuel and Luise, Giulia and Terenin, Alexander and Amos, Brandon and Deisenroth, Marc},
  title        = {Aligning time series on incomparable spaces},
  booktitle    = {International Conference on Artificial Intelligence and Statistics},
  pages        = {1036--1044},
  year         = {2021},
  organization = {Proceedings of Machine Learning Research},
}

@inproceedings{liu2018imitation,
  author       = {Liu, YuXuan and Gupta, Abhishek and Abbeel, Pieter and Levine, Sergey},
  title        = {Imitation from observation: Learning to imitate behaviors from raw video via context translation},
  booktitle    = {2018 Institute of Electrical and Electronics Engineers International Conference on Robotics and Automation},
  pages        = {1118--1125},
  year         = {2018},
  organization = {Institute of Electrical and Electronics Engineers},
}

@inproceedings{jain2024vid2robot,
  author    = {Jain, Vidhi and Attarian, Maria and Joshi, Nikhil J. and Wahid, Ayzaan and Driess, Danny and Vuong, Quan and Sanketi, Pannag R. and Sermanet, Pierre and Welker, Stefan and Chan, Christine and Gilitschenski, Igor and Bisk, Yonatan and Dwibedi, Debidatta},
  title     = {Vid2Robot: End-to-End Video-Conditioned Policy Learning with Cross-Attention Transformers},
  booktitle = {Robotics: Science and Systems},
  year      = {2024},
}

@inproceedings{kareer2025egomimic,
  author    = {Kareer, Simar and Patel, Dhruv and Punamiya, Ryan and Mathur, Pranay and Cheng, Shuo and Wang, Chen and Hoffman, Judy and Xu, Danfei},
  title     = {EgoMimic: Scaling Imitation Learning via Egocentric Video},
  booktitle = {Institute of Electrical and Electronics Engineers International Conference on Robotics and Automation},
  year      = {2025},
  pages     = {13226--13233},
  doi       = {10.1109/ICRA55743.2025.11127989},
}

@inproceedings{bahl2023affordances,
  author    = {Bahl, Shikhar and Mendonca, Russell and Chen, Lili and Jain, Unnat and Pathak, Deepak},
  title     = {Affordances from Human Videos as a Versatile Representation for Robotics},
  booktitle = {Proceedings of the Institute of Electrical and Electronics Engineers/Computer Vision Foundation Conference on Computer Vision and Pattern Recognition},
  pages     = {13778--13790},
  year      = {2023},
}

@article{zhu2026vision,
  author  = {Zhu, Yifeng and Lim, Arisrei and Stone, Peter and Zhu, Yuke},
  title   = {Vision-Based Manipulation from Single Human Video with Open-World Object Graphs},
  journal = {Autonomous Robots},
  volume  = {50},
  pages   = {27},
  year    = {2026},
  doi     = {10.1007/s10514-026-10253-8},
}

@inproceedings{feng2026human,
  author    = {Feng, Zhiyuan and Li, Qixiu and Liang, Huizhi and Yang, Rushuai and Shen, Yichao and Du, Zhiying and Zhang, Zhaowei and Deng, Yu and Li, Zhao and Zhao, Hao and Lu, Zongqing and Mees, Oier and Pollefeys, Marc and Yang, Jiaolong and Guo, Baining},
  title     = {From Human Videos to Robot Manipulation: A Survey on Scalable Vision-Language-Action Learning with Human-Centric Data},
  booktitle = {Proceedings of the Thirty-Fifth International Joint Conference on Artificial Intelligence},
  pages     = {7845--7854},
  doi       = {10.24963/ijcai.2026/871},
  year      = {2026},
}

@misc{fang2026densereward,
  author        = {Fang, Yu and Dong, Wanxi and Liu, Jiaqi and others},
  title         = {DenseReward: Dense Reward Learning via Failure Synthesis for Robotic Manipulation},
  year          = {2026},
  eprint        = {2607.13033},
  archivePrefix = {arXiv},
}

@article{sakoe1978dynamic,
  author    = {Sakoe, Hiroaki and Chiba, Seibi},
  title     = {Dynamic programming algorithm optimization for spoken word recognition},
  journal   = {IEEE transactions on acoustics, speech, and signal processing},
  volume    = {26},
  number    = {1},
  pages     = {43--49},
  year      = {1978},
  publisher = {Institute of Electrical and Electronics Engineers},
}

@inproceedings{ayalew2025progressor,
  author    = {Ayalew, Tewodros W. and Zhang, Xiao and Wu, Kevin Yuanbo and Jiang, Tianchong and Maire, Michael and Walter, Matthew R.},
  title     = {PROGRESSOR: A Perceptually Guided Reward Estimator with Self-Supervised Online Refinement},
  booktitle = {Proceedings of the Institute of Electrical and Electronics Engineers/Computer Vision Foundation International Conference on Computer Vision},
  pages     = {10297--10306},
  year      = {2025},
}

@inproceedings{diwan2025noise,
  author    = {Diwan, Anish Abhijit and Urain, Julen and Kober, Jens and Peters, Jan},
  title     = {Noise-Conditioned Energy-Based Annealed Rewards (NEAR): A Generative Framework for Imitation Learning from Observation},
  booktitle = {The Thirteenth International Conference on Learning Representations},
  pages     = {29320--29341},
  year      = {2025},
}

@inproceedings{rupf2025zilot,
  author    = {Rupf, Thomas and Bagatella, Marco and G{\"u}rtler, Nico and Frey, Jonas and Martius, Georg},
  title     = {{Zero-Shot Offline Imitation Learning via Optimal Transport}},
  booktitle = {Proceedings of the 42nd International Conference on Machine Learning},
  pages     = {52345--52381},
  year      = {2025},
  publisher = {PMLR},
}

@inproceedings{wang2024timeyourrewards,
  author    = {Wang, Huaxiaoyue and Huey, William and Wu, Anne and Artzi, Yoav and Choudhury, Sanjiban},
  title     = {{Time Your Rewards: Learning Temporally Consistent Rewards from a Single Video Demonstration}},
  booktitle = {CoRL Workshop on Whole-Body Control and Bimanual Manipulation},
  year      = {2024},
}

@inproceedings{kedia2025rhyme,
  author    = {Kedia, Kushal and Dan, Prithwish and Chao, Angela and Pace, Maximus Adrian and Choudhury, Sanjiban},
  title     = {{One-Shot Imitation under Mismatched Execution}},
  booktitle = {IEEE International Conference on Robotics and Automation},
  pages     = {15649--15656},
  doi       = {10.1109/ICRA55743.2025.11128594},
  year      = {2025},
}
